\documentclass[10pt,twocolumn,letterpaper]{article}

\usepackage[pagenumbers]{cvpr} %

\usepackage{cuted} %

\usepackage{currfile} %

\usepackage{caption} %

\makeatletter
\renewcommand\paragraph{\@startsection{paragraph}{4}{\z@}{0.5em \@plus 0.3em \@minus 0.1em}{-1em}{\normalfont\normalsize\bfseries}}
\makeatother

\usepackage{enumitem}
\usepackage{colortbl}
\definecolor{oursbg}{HTML}{E6E8F6}
\newcommand{\oursrow}{\rowcolor{oursbg}}
\usepackage{makecell}

\usepackage{xspace}
\newcommand{\ours}{Uspace\xspace}

\usepackage{fontawesome5} %

\newcommand{\codeurl}{https://github.com/H-EmbodVis/Uspace}

\definecolor{cvprblue}{rgb}{0.21,0.49,0.74}
\usepackage[breaklinks,colorlinks,allcolors=cvprblue]{hyperref}

\makeatletter
\patchcmd{\@maketitle}{\vspace*{12pt}}{\@topsepadd\z@}{}{\PackageWarning{arxiv}{could not patch \string\@maketitle}}
\makeatother
\AddToShipoutPicture*{\AtTextUpperLeft{%
  \put(0,13){\includegraphics[height=25pt]{fig/logos/uspace_wordmark}}%
  \put(\LenToUnit{\textwidth},14){\makebox[0pt][r]{%
    \includegraphics[height=29pt]{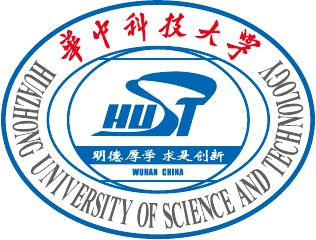}\hspace{9pt}%
    \includegraphics[height=29pt]{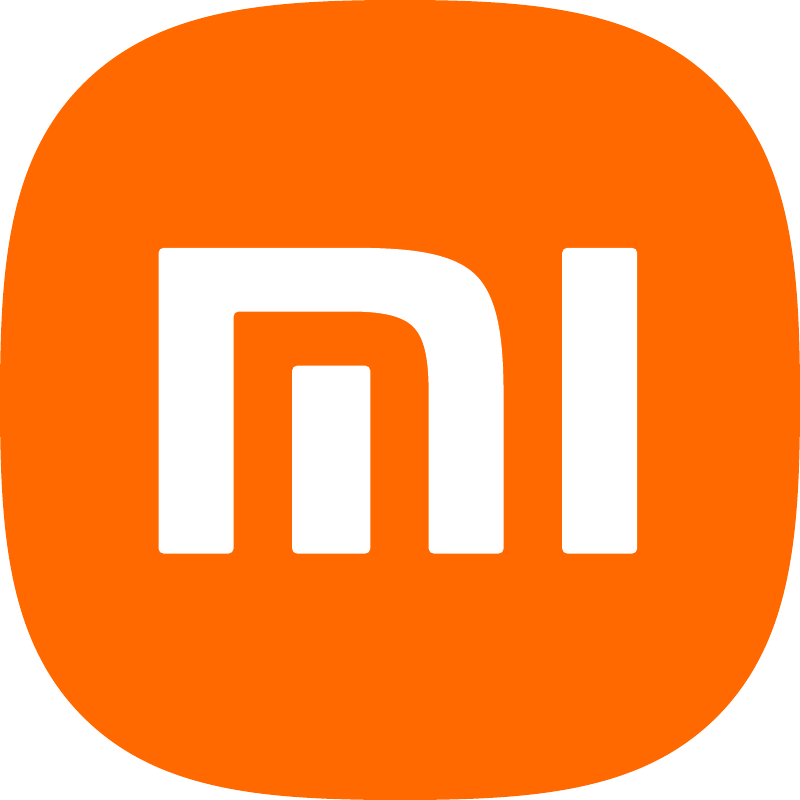}}}%
  \put(0,9){\color{gray}\rule{\textwidth}{1.0pt}}%
}}

\title{One Native MLLM to Unify Streaming Spatial Reasoning and Reconstruction}

\author{
Yiran Guan$^{1*}$\qquad
Cheng Wang$^{1*}$\qquad
Yuhan Liu$^{2}$\qquad
Pei Fu$^{2}$\qquad
Zhenbo Luo$^{2}$\\
Jian Luan$^{2}$\qquad
Dingkang Liang$^{1}$\qquad
Xiang Bai$^{1}$\\[0.2em]
{\normalsize $^{1}$Huazhong University of Science and Technology\qquad $^{2}$SeerRay-Lab, Xiaomi}\\[0.2em]
{\normalsize \faGithub~\texttt{\codeurl}}
}

\begin{document}
\maketitle
\begin{strip}
\centering
\includegraphics[width=\textwidth]{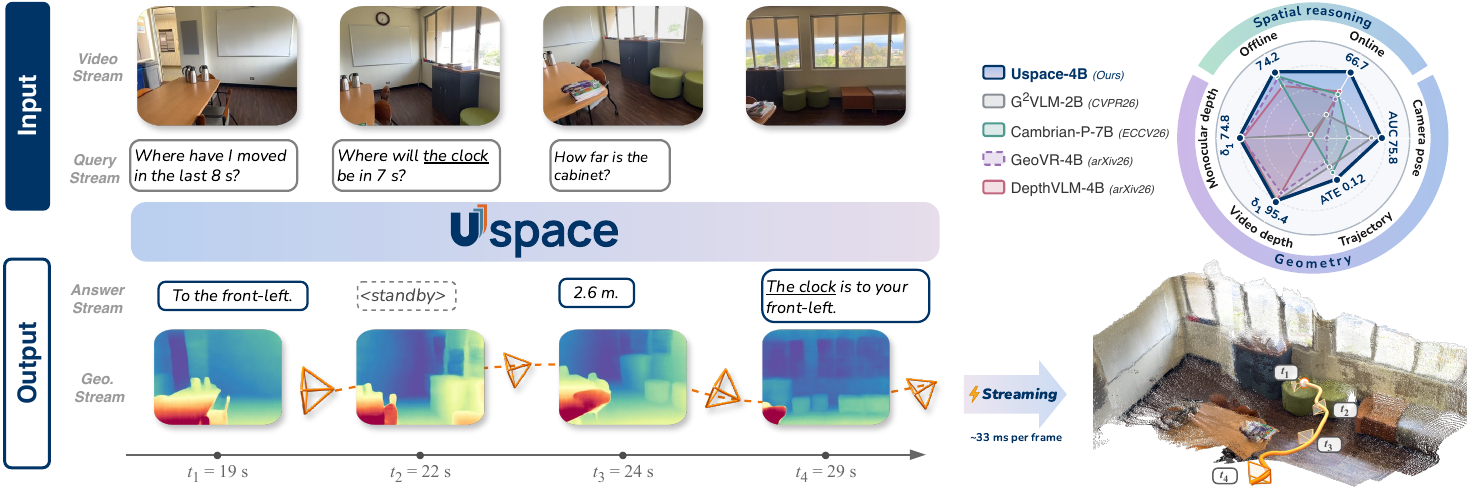}
\captionsetup{hypcap=false,skip=4pt}%
\captionof{figure}{\ours predicts the depth and camera pose of each incoming frame and answers spatial questions once it has seen enough (left), and the per-frame geometry accumulates into a 3D reconstruction (bottom right).
Top right compares \ours-4B with other MLLMs that output geometry (\cref{tab:spatial,tab:geometry}), with the scores of \ours-4B labeled on each axis.}
\label{fig:fig1}
\captionsetup{hypcap=true}
\end{strip}
{\let\thefootnote\relax\footnotetext{\raggedright $^{*}$Equal contribution.\\Work done during Y.~Guan's and C.~Wang's internships at Xiaomi.}}
\begin{abstract}
Answering spatial questions about a video stream requires understanding its geometry, and recovering depth and camera pose makes this understanding explicit.
Yet 3D reconstruction models only recover geometry without reasoning, whereas multimodal large language models (MLLMs) output no or only partial geometry, or rely on a separate 3D module.
We present \textbf{\ours}, a native MLLM that unifies streaming spatial reasoning and 3D reconstruction.
In a single causal pass over the incoming video, prediction heads decode per-frame dense depth and camera pose directly from the MLLM's hidden states, while the model draws on the same states to answer questions and decide when to respond as frames arrive.
\ours thus requires no external geometry module, as the MLLM itself serves as the online 3D reconstructor.
Since online geometry relies on correspondence across frames while standard ViTs process frames independently, we introduce \textbf{StreamLink}, which adds early temporal modeling to the vision encoder and links each frame to past frames before its tokens enter the LLM.
We train \ours on a mixture of geometric and spatial instruction data, and find that geometric supervision in turn improves spatial reasoning.
\ours-4B matches the streaming reconstruction model CUT3R in Co3Dv2 pose and surpasses it in KITTI video depth, while the same weights reach $74.2$ on VSI-Bench, the best among the compared spatial MLLMs.
It further attains an answer-timing accuracy of $96.1\%$ on Stream3D-Bench and processes each streamed frame in about $33$\,ms on a single GPU.
These results suggest that 3D reconstruction and spatial reasoning, long handled by separate models, can be served by one simple MLLM.
\end{abstract}
\definecolor{advrevink}{HTML}{C2185B}
\providecommand{\advrev}[1]{#1}%
\providecommand{\crev}[1]{#1}%
\section{Introduction}
\label{sec:intro}

Video spatial reasoning, such as estimating inter-object distances, relative directions, or camera motion, depends on the 3D geometry of the observed scene~\cite{vsibench,cambrians}.
Answering such queries requires knowing where each object lies relative to the camera and where the camera was upon observation, which corresponds directly to per-frame depth and camera pose.
While a multimodal large language model (MLLM) must grasp geometry to reason about space, explicitly recovering dense depth and camera pose makes this understanding directly supervisable and \crev{measurable}, rather than leaving it implicit in text answers.
In streaming scenarios such as embodied perception, this geometry must be reconstructed online from causal observations as questions arrive on the fly.

Yet 3D reconstruction and spatial reasoning are still \crev{largely} handled by separate models.
3D reconstruction models recover dense depth and camera pose~\cite{dust3r,vggt,pi3}, even online~\cite{cut3r,streamvggt,stream3r}, but cannot reason about the scene to answer spatial questions.
Conversely, although MLLMs can answer complex spatial questions~\cite{spatialvlm,vsibench,cambrians}, most produce no geometric outputs at all, even when their internal representations are supervised by a 3D teacher during training~\cite{geovr,threedrs}.
Other MLLMs decode only partial geometry, such as single-image depth~\cite{depthlm,depthvlm} or camera pose alone~\cite{cambrianp}.
The remaining methods rely on external modules, either running a separate 3D backbone alongside the MLLM on every frame~\cite{vlm3r,spatialmllm,stream3dvlm,spatime} with bounded geometric capacity, or invoking heavy multi-view geometry modules~\cite{g2vlm,omniview} that hinder efficient streaming inference.
As a result, no existing MLLM natively predicts both dense depth and camera pose for each incoming frame while answering questions over the stream.

In this paper, we present \textbf{\ours}, a native MLLM that unifies streaming spatial reasoning and 3D reconstruction (\cref{fig:fig1}).
In a single causal pass over the incoming video, a depth head decodes a dense depth map from the hidden states of each frame's visual tokens, and a camera head decodes its camera pose from those of a learnable \texttt{<camera>} query appended to the frame.
The model uses these same hidden states to answer questions interleaved with the video stream and to decide when sufficient evidence has arrived to respond~\cite{streamo,stream3dvlm}.
\ours thus needs no external 3D module, as the MLLM itself is the online reconstructor.
A causal MLLM fits this role because it processes a stream the same way as streaming reconstruction models~\cite{cut3r,streamvggt,stream3r}.
It encodes each frame once and keeps the history in its key-value cache, so the geometry of each new frame can be inferred from all prior frames without re-processing them.

Recovering the geometry of a stream, however, requires finer correspondence across frames than semantic understanding does.
The vision encoder of a standard MLLM encodes each frame independently and merges adjacent patches before the LLM, leaving each visual token to cover a coarse image region \crev{before any cross-frame modeling}.
We therefore introduce \textit{StreamLink}, which incorporates early temporal modeling into the vision encoder to link each frame with past views prior to patch merging.
By attending to a streaming key-value cache of the anchor frame, a sliding window of recent frames, and past camera tokens, each incoming frame \crev{attends to recent views at patch resolution and to the anchor that defines the global coordinate system}.

We train \ours in a single stage on a mixture of over 190K geometric sequences from 36 public datasets and 1M spatial instruction samples, with the emphasis shifting gradually from geometry to language.
We find that explicit geometric supervision improves spatial reasoning. Our ablations further show that \crev{training both the vision encoder and the LLM is needed for 3D recovery, as freezing either degrades all multi-frame geometry metrics}.

We evaluate \ours-4B and \ours-9B on both 3D reconstruction and spatial reasoning (\cref{fig:fig1}, top right).
In camera pose estimation on Co3Dv2, \ours-4B reaches $75.8$ AUC@30, on par with the dedicated streaming reconstruction models CUT3R~\cite{cut3r} ($75.4$) and StreamVGGT~\cite{streamvggt} ($75.3$).
On streamed videos, %
it also has lower video depth error (AbsRel) than CUT3R on ScanNet and KITTI (KITTI AbsRel $0.077$ \vs $0.111$) and has lower trajectory error (ATE) on ScanNet and Sintel.
With the same weights, it leads the compared spatial MLLMs on the streaming OST-Bench~\cite{ostbench} and Stream3D-Bench~\cite{stream3dvlm} and on the offline VSI-Bench~\cite{vsibench}, reaches an answer-timing accuracy of $96.1\%$ on Stream3D-Bench, and processes each streamed frame in about $33$\,ms on a single GPU.
\ours-9B is on par with \ours-4B in geometry and streaming spatial reasoning and further improves MindCube-Tiny~\cite{mindcube} to $92.5$, the best among all compared methods.
Overall, the results on 3D reconstruction and spatial reasoning indicate that a single MLLM can handle both tasks over a video stream.

In summary, our main contributions are as follows:
\begin{itemize}[noitemsep, topsep=0pt, parsep=0pt, partopsep=0pt, leftmargin=*]
\item[$\bullet$] We propose \textbf{\ours}, a native MLLM that jointly decodes per-frame depth and camera pose while answering spatial questions in a single causal pass over a video stream.
\item[$\bullet$] We introduce \textbf{StreamLink} to establish early patch-level temporal correspondence inside the vision encoder, and design a single-stage training recipe in which explicit geometric supervision \crev{enhances} spatial reasoning.
\item[$\bullet$] \ours matches CUT3R in Co3Dv2 camera pose and surpasses it in video depth, leads spatial MLLMs on VSI-Bench and Stream3D-Bench, and maintains high streaming efficiency at about 33 ms per frame.
\end{itemize}
\section{Related Work}
\label{sec:related}

\paragraph{Spatial understanding with MLLMs.}
Early efforts improve the spatial understanding of MLLMs with large-scale spatial instruction data, first on single images~\cite{spatialvlm} and then on multi-view images and videos~\cite{spar,cambrians}.
These models operate offline, as they observe the whole input before answering, although Cambrian-S~\cite{cambrians} also explores predictive sensing with surprise-based memory for continuous video.
For embodied agents that observe a scene continuously, recent work turns to the online setting, where frames arrive one at a time and the model answers using only those seen so far.
For example, Spatial-TTT~\cite{spatialttt} accumulates spatial evidence through online fast-weight updates.
Stream3D-VLM~\cite{stream3dvlm} further brings incremental geometry priors into online spatial reasoning and, following streaming video MLLMs~\cite{videollmonline,streamo,videostreamthink}, learns when to respond as the video unfolds.
However, these models either reason about space without explicit 3D geometry or rely on a separate reconstruction model to provide it.

\paragraph{Geometry in MLLMs.}
Another line of work incorporates 3D geometry into MLLMs in three ways.
1) \textit{Geometry as input.}
VLM-3R~\cite{vlm3r} and Spatial-MLLM~\cite{spatialmllm} fuse features from a separate 3D encoder with the visual tokens, and Stream3D-VLM~\cite{stream3dvlm} and SpaTime~\cite{spatime} bring this design to streaming video with a frozen StreamVGGT~\cite{streamvggt}.
VEGA-3D~\cite{vega3d} instead takes implicit 3D priors from a pretrained video generation model.
These methods run a separate network beside the MLLM on every frame.
2) \textit{Geometry as supervision.}
GeoVR~\cite{geovr}, 3DRS~\cite{threedrs}, SpatioLM~\cite{spatiolm}, and Ross3D~\cite{ross3d} supervise the representations of MLLMs with 3D teachers or view reconstruction during training only, so the learned geometry is never produced as output.
3) \textit{Geometry as output.}
DepthLM~\cite{depthlm} predicts the metric depth of queried pixels as text.
DepthVLM~\cite{depthvlm} adds a dense depth head for single images, and Cambrian-P~\cite{cambrianp} learns per-frame camera tokens with pose supervision in a causal MLLM.
G$^2$VLM~\cite{g2vlm} and Omni-View~\cite{omniview} learn geometry jointly with spatial reasoning through dedicated geometry experts or modules that see all views at once.
However, none of these models predicts both dense depth and camera pose causally as each frame arrives.
\ours instead decodes per-frame dense depth and camera pose from the MLLM's own hidden states as the video streams in, without any separate 3D network.
\section{Method}
\label{sec:method}

\begin{figure*}[t]
\centering
\includegraphics[width=\textwidth]{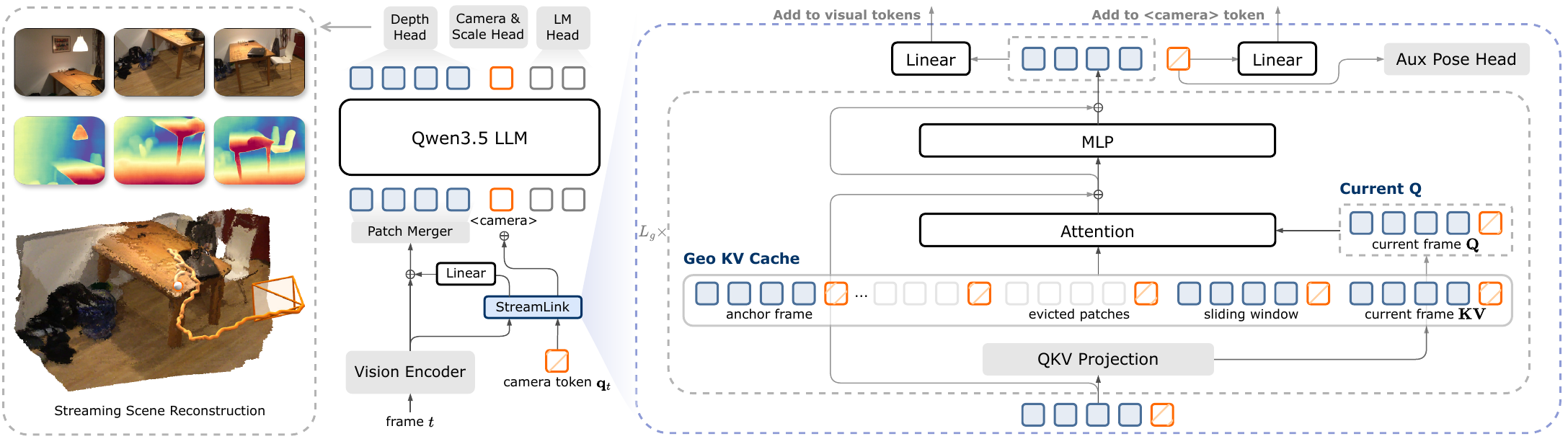}
\captionsetup{skip=4pt}%
\caption{Architecture overview of \ours.
Inside the vision encoder, StreamLink links the patches of each frame to the anchor frame, recent frames, and the camera tokens.
The LLM reads frames, \texttt{<camera>} queries, and dialogue in one causal stream, from which the heads decode depth, camera pose, and scale.
Blue, orange, and grey squares are visual tokens, \texttt{<camera>} queries, and dialogue tokens.}
\label{fig:overview}
\vspace{-4mm}%
\end{figure*}

\cref{fig:overview} gives an overview of \ours.
We first describe how a native MLLM processes a video stream (\cref{sec:method_stream}) and how geometry is decoded from its hidden states (\cref{sec:method_geometry}).
Then we introduce StreamLink, which links each incoming frame to past frames before its tokens enter the LLM (\cref{sec:method_gc}).
Finally, we interleave dialogue with the stream (\cref{sec:method_language}) and define the training objective (\cref{sec:method_training}).

\subsection{Streaming Formulation}
\label{sec:method_stream}

We build \ours on Qwen3.5 series~\cite{qwen35}, a native MLLM whose causal LLM interleaves full-attention layers with Gated DeltaNet layers~\cite{gateddeltanet}.
Given a stream of frames $I_1, I_2, \dots$, let $\mathbf{v}_t$ denote the visual tokens of frame $I_t$ produced by the vision encoder and merger.
Unlike the native video format, which merges every two consecutive frames into one temporal patch, we encode each frame on its own, so that $\mathbf{v}_t$ is available as soon as $I_t$ arrives and holds dense features of $I_t$ alone, from which its depth map and camera pose are predicted.
Right after $\mathbf{v}_t$ we append a learnable query $\mathbf{c}_t$, the embedding of a reserved \texttt{<camera>} token, with one embedding for the first frame and a shared one for all later frames.
Dialogue tokens $\mathbf{d}_t$, which may be empty, follow each frame, so the LLM reads a single interleaved sequence $\mathbf{x} = [\mathbf{v}_1, \mathbf{c}_1, \mathbf{d}_1, \dots, \mathbf{v}_t, \mathbf{c}_t, \mathbf{d}_t, \dots]$.
Let $\mathbf{x}_{\le \mathbf{c}_t}$ denote the prefix of $\mathbf{x}$ that ends with $\mathbf{c}_t$, and $\mathbf{H}(\cdot)$ the hidden states of the LLM.
At every frame, \ours decodes geometry $(\hat{D}_t, \hat{g}_t, \hat{s}_t) = \Phi(\mathbf{H}(\mathbf{x}_{\le \mathbf{c}_t}))$ and generates answers $\mathbf{a}_t \sim p_\theta(\cdot \mid \mathbf{x}_{< \mathbf{a}_t})$ from the same causal context, where $\hat{D}_t$, $\hat{g}_t$, and $\hat{s}_t$ are the depth map, camera pose, and scale of frame $t$, $\Phi$ denotes the prediction heads of \cref{sec:method_geometry}, and $\mathbf{a}_t$ is the reply within $\mathbf{d}_t$.
All outputs at frame $t$ depend only on $I_{1:t}$ and the dialogue so far, so the stream is processed incrementally.
Each frame is encoded once, the full-attention layers reuse their KV cache, and the linear-attention layers carry their recurrent state forward.

\subsection{Geometry Prediction Heads}
\label{sec:method_geometry}

\paragraph{Depth and camera heads.}
A DPT head~\cite{dpt} decodes the dense depth $\hat{D}_t$ from the hidden states of the visual tokens $\mathbf{v}_t$ at several intermediate layers and the last layer of the LLM.
A camera head in the style of VGGT~\cite{vggt} takes the last hidden state of $\mathbf{c}_t$ and predicts the camera pose $\hat{g}_t$, \ie the camera-to-world translation $\hat{\tau}_t$, a unit quaternion for rotation, and the field of view, with a transformer trunk that attends causally over frames.
Both heads read the same hidden states that produce text and learn from ground truth alone, without geometric priors from any 3D teacher.

\paragraph{Scale normalization.}
Absolute scale is ambiguous from a single frame, so all geometry of a stream is expressed relative to the mean valid depth $\sigma_0$ of its first frame.
Ground-truth depths and camera translations are divided by $\sigma_0$, and the predicted depth by the same statistic $\hat{\sigma}_0$ of its first frame.
A small scale head on $\mathbf{c}_t$ additionally regresses $\log \hat{s}_t$ toward $\log \sigma_0$ as an auxiliary loss.

\subsection{StreamLink}
\label{sec:method_gc}

In the formulation above, all cross-frame modeling happens inside the LLM.
However, the vision encoder encodes each frame independently, and its $2{\times}2$ merger compresses the patches so that every visual token already covers a $32{\times}32$-pixel region when it reaches the LLM.
\crev{Cross-frame correspondence in the LLM is thus limited to this coarse resolution.}
StreamLink addresses this by linking each incoming frame to past frames inside the vision encoder, at its $16{\times}16$-pixel patch resolution and before the merger.

Specifically, StreamLink consists of $L_g{=}4$ transformer blocks inserted between the last block of the vision encoder and the merger, initialized by copying its last four blocks.
For frame $t$, let $\mathbf{P}_t$ denote its patch tokens and $\mathbf{q}_t$ a learnable StreamLink camera token.
In every block, the queries of frame $t$, \ie its patches and its camera token, attend to a streaming geometric KV cache
\begin{equation}
\mathcal{K}_t = \underbrace{\mathbf{P}_1}_{\text{anchor}} \;\cup\; \underbrace{\{\mathbf{P}_\tau\}_{\tau = t-W+1}^{t}}_{\text{window}} \;\cup\; \underbrace{\{\mathbf{q}_\tau\}_{\tau=1}^{t}}_{\text{camera memory}},
\label{eq:gc_keys}
\end{equation}
where $W{=}8$, so attention is bidirectional within a frame and causal across frames.
The window provides fine-grained correspondence with recent views, the anchor keeps every frame aligned with the first frame, which defines the coordinate system, and the camera memory summarizes the trajectory so far.
This key set follows the attention-sink design of streaming transformers~\cite{streamingllm,lingbotmap}, which keep the initial tokens beside a sliding window of recent tokens, with the anchor frame as the sink and the recent frames as the window.
\crev{The keys of a frame are thus a fixed number of patches plus one camera token per past frame.}

Unlike streaming reconstruction models that decode geometry from such a cache, StreamLink only refines the visual tokens inside the vision encoder, and geometry is decoded from the LLM.
Let $\tilde{\mathbf{P}}_t$ and $\tilde{\mathbf{q}}_t$ denote the patch tokens and the camera token of frame $t$ after the last StreamLink block.
They enter the original path through two linear layers $\mathbf{Z}$ and $\mathbf{Z}_c$, both initialized to zero,
\begin{equation}
\begin{aligned}
\mathbf{P}_t &\leftarrow \mathbf{P}_t + \mathbf{Z}\big(\tilde{\mathbf{P}}_t - \mathbf{P}_t\big), \\
\mathbf{e}(\mathbf{c}_t) &\leftarrow \mathbf{e}(\mathbf{c}_t) + \mathbf{Z}_{c}\big(\mathrm{LN}(\tilde{\mathbf{q}}_t)\big),
\end{aligned}
\label{eq:gc_out}
\end{equation}
where $\mathbf{e}(\mathbf{c}_t)$ is the input embedding of the \texttt{<camera>} query.
\crev{StreamLink thus leaves the pretrained MLLM unchanged at initialization}, and inherits the weights of the MLLM's own vision encoder instead of introducing a separate geometry encoder.

\subsection{Streaming Dialogue}
\label{sec:method_language}

Following streaming video MLLMs~\cite{streamo,videostreamthink,stream3dvlm,onestreamer}, we organize the stream as a multi-turn dialogue.
Each user turn carries a newly arrived frame and its \texttt{<camera>} query, plus a question if one is asked at that moment.
Each assistant turn starts with one of three state tokens, \texttt{<silence>} when no question is pending, \texttt{<standby>} when a question is pending but the evidence has not been observed yet, and \texttt{<response>} when the model can answer, in which case the answer follows.
At inference, \ours appends new frames, decodes the state, and generates an answer only after \texttt{<response>}, so the model decides by itself when it has seen enough.
Since each \texttt{<camera>} query follows the visual tokens of its frame, geometry is decoded with the same token pattern with or without dialogue.
Geometry-only sequences therefore mostly omit the dialogue, and offline questions become single-turn conversations.

\subsection{Training Objective}
\label{sec:method_training}

\begin{table*}[t]
\providecommand{\hdrmid}[3]{\smash{\raisebox{\dimexpr(\arraystretch\normalbaselineskip*#1+(\aboverulesep+\belowrulesep+\cmidrulewidth)*#2)/2\relax}{#3}}}%
\definecolor{markgreen}{RGB}{77,153,0}%
\definecolor{markred}{RGB}{153,0,0}%
\providecommand{\cmark}{{\color{markgreen}\usefont{U}{pzd}{m}{n}\symbol{51}}}%
\providecommand{\xmark}{{\color{markred}\usefont{U}{pzd}{m}{n}\symbol{55}}}
\centering
\caption{Depth, point map, and camera pose estimation.
All methods are evaluated by us with the same scoring code, and video frames arrive in temporal order.
\emph{Online}: causal temporal backbone. $^\ast$: pretrained geometry heads with a scale predicted from the full sequence.
\textbf{Bold} marks the best result among MLLMs. More video benchmarks are in the appendix.}
\label{tab:geometry}
\scriptsize
\setlength{\tabcolsep}{0.67pt}%
\begin{tabular}{l c cc cc c cc cc}
\toprule
& & \multicolumn{2}{c}{Monocular depth} & \multicolumn{2}{c}{Video depth} & Camera pose & \multicolumn{2}{c}{Video pose} & \multicolumn{2}{c}{Point map} \\
\cmidrule(lr){3-4} \cmidrule(lr){5-6} \cmidrule(lr){7-7} \cmidrule(lr){8-9} \cmidrule(lr){10-11}
& & Sintel & NYU-v2 & ScanNet & KITTI & Co3Dv2 & ScanNet & Sintel & ETH3D & 7-Scenes \\
\hdrmid{2}{1}{Method} & \hdrmid{2}{1}{Online} & AbsRel$\downarrow$\,/\,$\delta_1\!\uparrow$ & AbsRel$\downarrow$\,/\,$\delta_1\!\uparrow$ & AbsRel$\downarrow$\,/\,$\delta_1\!\uparrow$ & AbsRel$\downarrow$\,/\,$\delta_1\!\uparrow$ & RRA$\uparrow$\,/\,RTA$\uparrow$\,/\,AUC$\uparrow$ & ATE$\downarrow$\,/\,RPE$_r\!\downarrow$ & ATE$\downarrow$\,/\,RPE$_r\!\downarrow$ & Acc.$\downarrow$\,/\,Comp.$\downarrow$ & Acc.$\downarrow$\,/\,Comp.$\downarrow$ \\
\midrule
\multicolumn{11}{l}{\textit{Reconstruction models without language (reference)}} \\
VGGT~\cite{vggt} & \xmark & 0.335\,/\,0.598 & 0.056\,/\,0.951 & 0.026\,/\,0.985 & 0.052\,/\,0.968 & 98.85\,/\,96.98\,/\,88.42 & 0.037\,/\,0.397 & 0.167\,/\,0.491 & 0.272\,/\,0.278 & 0.024\,/\,0.026 \\ %
$\pi^3$~\cite{pi3} & \xmark & 0.280\,/\,0.616 & 0.054\,/\,0.956 & 0.018\,/\,0.993 & 0.037\,/\,0.985 & 99.10\,/\,97.24\,/\,87.73 & 0.032\,/\,0.359 & 0.073\,/\,0.277 & 0.190\,/\,0.214 & 0.016\,/\,0.022 \\ %
CUT3R~\cite{cut3r} & \cmark & 0.419\,/\,0.521 & 0.081\,/\,0.914 & 0.060\,/\,0.965 & 0.111\,/\,0.883 & 95.72\,/\,92.41\,/\,75.35 & 0.096\,/\,0.627 & 0.203\,/\,0.631 & 0.604\,/\,0.730 & 0.024\,/\,0.027 \\
StreamVGGT~\cite{streamvggt} & \cmark & 0.313\,/\,0.634 & 0.051\,/\,0.960 & 0.054\,/\,0.971 & 0.164\,/\,0.720 & 98.43\,/\,95.00\,/\,75.26 & 0.049\,/\,0.497 & 0.232\,/\,0.711 & 0.645\,/\,0.624 & 0.046\,/\,0.030 \\
\midrule
\multicolumn{11}{l}{\textit{MLLMs that output geometry}} \\
G$^2$VLM-2B~\cite{g2vlm} & \xmark & \textbf{0.319}\,/\,0.543 & \textbf{0.077}\,/\,\textbf{0.935} & 0.062\,/\,\textbf{0.972} & 0.123\,/\,0.858 & 96.58\,/\,92.29\,/\,57.25 & 0.138\,/\,1.383 & 0.285\,/\,1.452 & \textbf{0.518}\,/\,\textbf{0.306} & 0.064\,/\,\textbf{0.022} \\
GeoVR-$\Omega$-4B$^\ast$~\cite{geovr} & \xmark & 0.418\,/\,0.508 & 0.086\,/\,0.921 & 0.096\,/\,0.914 & 0.242\,/\,0.548 & 29.54\,/\,30.79\,/\,4.86 & 0.191\,/\,4.163 & 0.393\,/\,4.194 & 0.851\,/\,0.999 & 0.085\,/\,0.044 \\
DepthVLM-4B~\cite{depthvlm} & \xmark & 0.482\,/\,0.481 & 0.096\,/\,0.909 & 0.103\,/\,0.899 & 0.085\,/\,0.930 & -- & -- & -- & -- & -- \\
Cambrian-P-7B~\cite{cambrianp} & \cmark & -- & -- & -- & -- & 61.51\,/\,61.51\,/\,24.59 & 0.075\,/\,0.906 & 0.311\,/\,2.647 & -- & -- \\ %
\oursrow
\textbf{\ours-4B (ours)} & \cmark & 0.326\,/\,\textbf{0.568} & 0.083\,/\,0.928 & \textbf{0.056}\,/\,0.964 & 0.077\,/\,\textbf{0.944} & \textbf{97.93}\,/\,\textbf{94.11}\,/\,\textbf{75.80} & 0.065\,/\,\textbf{0.767} & \textbf{0.168}\,/\,\textbf{0.699} & 0.817\,/\,0.847 & \textbf{0.042}\,/\,0.029 \\ %
\oursrow
\textbf{\ours-9B (ours)} & \cmark & 0.365\,/\,\textbf{0.568} & 0.085\,/\,0.923 & 0.057\,/\,0.967 & \textbf{0.076}\,/\,0.941 & 97.67\,/\,93.88\,/\,74.78 & \textbf{0.064}\,/\,0.772 & 0.179\,/\,\textbf{0.699} & 0.790\,/\,0.718 & 0.044\,/\,0.028 \\ %
\bottomrule
\end{tabular}
\vspace{-4mm}%
\end{table*}

The training loss is
\begin{equation}
\mathcal{L} = \mathcal{L}_{\mathrm{depth}} + \mathcal{L}_{\mathrm{cam}} + \mathcal{L}_{\mathrm{scale}} + \lambda_{\mathrm{aux}}\mathcal{L}_{\mathrm{aux}} + \mathcal{L}_{\mathrm{LM}},
\label{eq:loss}
\end{equation}
where $\mathcal{L}_{\mathrm{depth}}$ is an $\ell_1$ loss on log scale-normalized depth, $\mathcal{L}_{\mathrm{cam}}$ the camera loss of VGGT~\cite{vggt} together with a pairwise relative-pose term, $\mathcal{L}_{\mathrm{scale}}$ an $\ell_1$ loss between $\log \hat{s}_t$ and $\log \sigma_0$ on sources with metric ground truth, and $\mathcal{L}_{\mathrm{LM}}$ a focal loss~\cite{lin2017focal} on the state and the next-token loss on answers.
$\mathcal{L}_{\mathrm{aux}}$ applies $\mathcal{L}_{\mathrm{cam}}$ without the pairwise term to the auxiliary pose head (\cref{fig:overview}), an MLP on $\tilde{\mathbf{q}}_t$ that supervises StreamLink directly during training only, with $\lambda_{\mathrm{aux}}{=}0.3$.
Geometry terms use only frames with ground truth.
We train the vision encoder, StreamLink, the heads, and rank-16 LoRA adapters~\cite{lora} on all linear layers of the LLM.
\section{Experiments}
\label{sec:experiments}

We evaluate \ours on online 3D reconstruction (\cref{sec:exp_geometry}) and spatial understanding (\cref{sec:exp_spatial}) with a single checkpoint per model size, and ablate its design in \cref{sec:exp_ablation}.

\subsection{Experimental Setup}
\label{sec:exp_setup}

\paragraph{Implementation details.}
\ours is built on Qwen3.5-4B~\cite{qwen35} and trained for 41K steps on 64 H100 GPUs, covering about 86M geometry frames and each of the 1M language samples once.
All hyper-parameters are listed in the appendix.
To test a larger LLM, we also train \ours-9B on Qwen3.5-9B with the same recipe.
Unless noted, \ours refers to the 4B model, which all analyses use.
During inference, \ours processes the frames of a video stream and outputs every prediction at the frame it refers to.

\paragraph{Training data.}
Geometry supervision comes from 36 public datasets with camera poses and depth (190.8K sequences), sampled as windows of 2 to 32 frames that are temporally ordered or co-visible subsets in random order.
The 1M language samples are mostly streaming and offline spatial questions, with a small share of general image and video instructions.
Samples on scenes with ground-truth geometry also supervise the geometry of the frames they show, so that reconstruction is trained under the dialogue layout used at inference.
Every scene of the evaluation benchmarks is removed from all training sources.
More details are provided in the appendix.

\paragraph{Training schedule.}
We train both objectives in a single stage and shift their mixture over time.
Within each step, the share of GPUs that process geometry windows decays linearly from $95\%$ to $30\%$ and the others process language samples, each seen exactly once, so every update combines both objectives.
The model therefore first acquires reconstruction and then learns to answer while geometric supervision continues.

\paragraph{Benchmarks.}
For geometry, we evaluate monocular depth on Sintel~\cite{sintel} and NYU-v2~\cite{nyu}, point maps on ETH3D~\cite{eth3d} and 7-Scenes~\cite{sevenscenes}, and relative camera pose on Co3Dv2~\cite{co3d}.
We further evaluate video depth on ScanNet~\cite{scannet} and KITTI~\cite{kitti_depth}, and video pose on ScanNet and Sintel, with frames fed in temporal order~\cite{cut3r,pi3}.
For spatial understanding, OST-Bench~\cite{ostbench} and Stream3D-Bench~\cite{stream3dvlm} ask questions while the video is still arriving, and Stream3D-Bench additionally scores answer timing.
VSI-Bench~\cite{vsibench} and MindCube-Tiny~\cite{mindcube} provide the whole input before the question.
All protocols are detailed in the appendix.

\paragraph{Compared methods.}
For geometry, we compare with MLLMs that output geometry, %
namely the offline models G$^2$VLM~\cite{g2vlm}, GeoVR~\cite{geovr}, and DepthVLM~\cite{depthvlm} and the streaming Cambrian-P~\cite{cambrianp}, and list reconstruction models without language for reference, including the offline VGGT~\cite{vggt} and $\pi^3$~\cite{pi3} and the streaming CUT3R~\cite{cut3r} and StreamVGGT~\cite{streamvggt}.
All geometry results are measured by us with the official checkpoints in the same scoring harness.
For spatial understanding, we compare with general MLLMs~\cite{qwen3vl,qwen35}, offline spatial MLLMs~\cite{cambrians,vst,sensenovasi,spatialmllm,vlm3r,g2vlm,geovr,depthvlm}, and streaming spatial MLLMs~\cite{spatialttt,stream3dvlm,cambrianp}, all evaluated by us with their official inference code under the same protocol.

\subsection{Online 3D Reconstruction}
\label{sec:exp_geometry}

\begin{table*}[t]
\providecommand{\hdrmid}[3]{\smash{\raisebox{\dimexpr(\arraystretch\normalbaselineskip*#1+(\aboverulesep+\belowrulesep+\cmidrulewidth)*#2)/2\relax}{#3}}}%
\definecolor{markgreen}{RGB}{77,153,0}%
\definecolor{markred}{RGB}{153,0,0}%
\providecommand{\cmark}{{\color{markgreen}\usefont{U}{pzd}{m}{n}\symbol{51}}}%
\providecommand{\xmark}{{\color{markred}\usefont{U}{pzd}{m}{n}\symbol{55}}}
\centering
\caption{Spatial understanding.
Sub-columns are the categories of each benchmark, and ATA is answer-timing accuracy.
\emph{Geom.} marks geometry from an external 3D encoder (ext.) or from the model itself (own).
All models are evaluated by us with their official inference code under the same protocol, with 32 frames on VSI-Bench.
Models without ATA answer Stream3D-Bench offline. $^\S$ marks lenient answer parsing. \textbf{Bold} marks the best result.}
\label{tab:spatial}
\scriptsize
\setlength{\tabcolsep}{4.77pt}%
\begin{tabular}{l c cccc ccccc ccc cccc}
\toprule
& & \multicolumn{9}{c}{Streaming} & \multicolumn{7}{c}{Offline} \\
\cmidrule(lr){3-11} \cmidrule(lr){12-18}
& & \multicolumn{4}{c}{OST-Bench} & \multicolumn{5}{c}{Stream3D-Bench} & \multicolumn{3}{c}{VSI-Bench} & \multicolumn{4}{c}{MindCube-Tiny} \\
\cmidrule(lr){3-6} \cmidrule(lr){7-11} \cmidrule(lr){12-14} \cmidrule(lr){15-18}
\hdrmid{2}{2}{Method} & \hdrmid{2}{2}{Geom.}
& Avg & State & Info & AO
& Avg & Bwd. & RT & Fwd. & ATA
& Avg & Num. & MC
& Avg & Rot. & Among & Around \\
\midrule
\multicolumn{18}{l}{\textit{General MLLMs}} \\
Qwen2.5-VL-7B~\cite{qwen25vl} & --
& 40.4 & 43.0 & 51.5 & 29.3
& 27.5 & 24.7 & 37.6 & 20.3 & --
& 36.9 & 37.9 & 35.8
& 34.5 & 37.0 & 33.0 & 36.0 \\
Qwen3-VL-4B~\cite{qwen3vl} & --
& 48.9 & 50.2 & 64.1 & 34.9
& 32.8 & 25.9 & 47.4 & 25.2 & --
& 54.7 & 60.7 & 48.7
& 24.0 & 33.0 & 17.7 & 32.0 \\
Qwen3.5-4B~\cite{qwen35} & --
& 46.9 & 46.6 & 68.0 & 31.0
& 31.6$^\S$ & 25.3 & 46.4 & 23.2 & --
& 54.4 & 52.7 & 56.1
& 49.1 & 46.0 & 44.7 & 62.4 \\
\midrule
\multicolumn{18}{l}{\textit{Offline spatial MLLMs}} \\
Cambrian-S-7B~\cite{cambrians} & --
& 41.3 & 37.2 & 58.5 & 32.1
& 31.6 & 28.4 & 41.8 & 24.6 & --
& 63.5 & 64.1 & 63.0
& 37.8 & 33.0 & 38.8 & 39.2 \\
VST-7B~\cite{vst} & --
& 43.7 & 43.0 & 58.1 & 33.5
& 29.9 & 22.8 & 48.0 & 18.9 & --
& 56.3 & 60.5 & 52.1
& 39.0 & 36.5 & 37.8 & 44.0 \\
SenseNova-SI-1.5-8B~\cite{sensenovasi} & --
& 37.8 & 40.1 & 52.9 & 30.9
& 30.8 & 24.0 & 46.3 & 22.1 & --
& 67.1 & 66.0 & 68.2
& 92.0 & \textbf{89.5} & 93.3 & 90.8 \\
Spatial-MLLM-4B~\cite{spatialmllm} & ext.
& 27.4$^\S$ & 33.0 & 37.6 & 19.7
& 20.8 & 20.3 & 23.7 & 18.4 & --
& 48.4 & 52.7 & 44.2
& 33.0 & 40.0 & 29.2 & 36.8 \\
VLM-3R-7B~\cite{vlm3r} & ext.
& 43.3 & 39.0 & 58.5 & 35.4
& 31.1 & 25.3 & 45.0 & 22.9 & --
& 61.2 & 64.2 & 58.2
& 38.6 & 33.5 & 43.3 & 31.2 \\
G$^2$VLM-2B~\cite{g2vlm} & own
& 20.3$^\S$ & 27.5 & 27.7 & 17.4
& 2.3$^\S$ & 2.3 & 2.5 & 2.1 & --
& 0.5$^\S$ & 1.1 & 0.0
& 41.0 & 36.0 & 44.3 & 36.8 \\
GeoVR-$\Omega$-4B~\cite{geovr} & own
& 32.9 & 40.0 & 38.8 & 27.0
& 21.4 & 20.3 & 26.3 & 17.7 & --
& 64.3 & 63.5 & 65.1
& 33.0 & 35.0 & 33.8 & 29.6 \\
DepthVLM-4B~\cite{depthvlm} & own
& 42.1 & 45.9 & 52.9 & 33.0
& 32.0 & 25.7 & 45.9 & 24.4 & --
& 49.9 & 54.6 & 45.2
& 23.0 & 33.0 & 20.3 & 21.6 \\
\midrule
\multicolumn{18}{l}{\textit{Streaming spatial MLLMs}} \\
Spatial-TTT-2B~\cite{spatialttt} & --
& 28.4 & 26.1 & 39.4 & 24.3
& 19.6 & 17.5 & 27.2 & 14.0 & --
& 59.9 & 58.5 & 61.2
& 71.3 & 58.0 & 70.7 & 83.6 \\
Stream3D-VLM-4B~\cite{stream3dvlm} & ext.
& 33.1$^\S$ & 31.0 & 43.3 & 26.9
& 56.6 & 56.3 & 63.2 & 50.1 & 68.5
& 50.7 & 52.0 & 49.5
& 32.5 & 33.0 & 29.0 & 40.4 \\
Cambrian-P-7B~\cite{cambrianp} & own
& 39.6 & 36.6 & 56.7 & 31.0
& 26.8 & 22.1 & 36.0 & 22.4 & --
& 67.2 & 63.1 & 71.3
& 35.1 & 37.0 & 33.2 & 38.4 \\
\oursrow
\textbf{\ours-4B (ours)} & own
& 65.9 & \textbf{64.4} & 80.6 & 54.0
& \textbf{67.5} & \textbf{64.3} & 67.4 & \textbf{70.9} & \textbf{96.1}
& \textbf{74.2} & \textbf{74.5} & 74.0
& 88.8 & 67.5 & 95.2 & 90.4 \\
\oursrow
\textbf{\ours-9B (ours)} & own
& \textbf{66.3} & 62.6 & \textbf{82.4} & \textbf{54.9}
& 67.2 & 63.6 & \textbf{68.7} & 69.3 & \textbf{96.1}
& 74.0 & 74.0 & \textbf{74.1}
& \textbf{92.5} & 82.5 & \textbf{95.8} & \textbf{92.4} \\
\bottomrule
\end{tabular}
\vspace{-4mm}%
\end{table*}

\begin{figure}[t]
\centering
\includegraphics[width=\columnwidth]{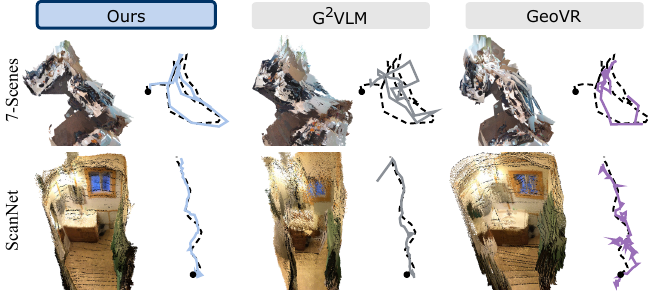}
\captionsetup{skip=4pt}%
\caption{Reconstruction by MLLMs that output geometry.
Similarity-aligned point maps and top-down camera paths (ground truth dashed).}
\label{fig:recon_main}
\vspace{-4mm}%
\end{figure}

\paragraph{Comparison with MLLMs.}
Among MLLMs that output geometry, \ours gives the best camera pose, although it reads each frame only once and in order.
On Co3Dv2, it exceeds G$^2$VLM, which attends to all views at once, by $18.5$ AUC@30 (\cref{tab:geometry}), and on ordered videos it has the lowest trajectory error (ATE) on both benchmarks, so its trajectories follow the ground truth where G$^2$VLM and GeoVR drift or jitter (\cref{fig:recon_main}).
G$^2$VLM, which sees all views at once, leads on ETH3D point maps, whose unordered and distant views favour offline models, as the dedicated models below show. \cref{sec:analysis} traces the ETH3D gap to relative pose.

\paragraph{Comparison with 3D reconstruction models.}
\ours matches the streaming reconstruction models CUT3R and StreamVGGT, which are trained for geometry alone, on Co3Dv2 camera pose and surpasses both on KITTI video depth, although the same weights also answer spatial questions.
The offline VGGT and $\pi^3$ remain ahead, but this gap also separates them from the online CUT3R and StreamVGGT, which trail them by about $13$ Co3Dv2 AUC and have more than twice their ETH3D errors.
The scale head of \ours further gives metric geometry without alignment, with a $36\%$ lower unaligned ScanNet ATE than CUT3R (see the appendix).

\subsection{Spatial Understanding}
\label{sec:exp_spatial}

\paragraph{Streaming benchmarks.}
On the streaming benchmarks (\cref{tab:spatial}), MLLMs built for offline input, including spatial models trained on large corpora, stay below $49$ on OST-Bench and $33$ on Stream3D-Bench, whereas \ours reaches $65.9$ and $67.5$.
The strongest competitor, Stream3D-VLM-4B, feeds a frozen 1.2B-parameter StreamVGGT into its LLM, yet \ours surpasses it by $10.9$ on Stream3D-Bench with $0.31$B geometry parameters learned inside the MLLM.
\ours also answers at the right moment far more often, with an answer-timing accuracy (ATA) of $96.1\%$ \vs $68.5\%$, as it waits until the queried evidence arrives (\cref{fig:case_study}).

\paragraph{Offline benchmarks.}
Reading the input causally does not cost offline spatial reasoning either.
On VSI-Bench, the 4B \ours outperforms every compared model, including 7B and 8B spatial MLLMs trained on large spatial corpora and models that add a geometry encoder or predict geometry themselves, and the strongest, Cambrian-P-7B, trails by $7.0$ with the same 32 frames.
With identical inputs, it improves over its base Qwen3.5 by $19.8$ on VSI-Bench and $39.7$ on MindCube-Tiny, and \ours-9B reaches $92.5$ on MindCube-Tiny, the best in \cref{tab:spatial}.
In contrast, G$^2$VLM does not support long-video understanding.
It answers MindCube-Tiny, whose questions show two to four views, but on longer videos it replies with text outside the answer format, hence its low scores on OST-Bench, Stream3D-Bench, and VSI-Bench.
\ours instead keeps long-video spatial understanding while reconstructing the stream.

\subsection{Ablation Studies}
\label{sec:exp_ablation}

\paragraph{Which parts compute geometry.}
\Cref{tab:ablation} trains geometry-only variants of the base MLLM with the same data and steps, freezing either the vision encoder or the LLM.
Freezing either part degrades all multi-frame metrics, so the whole MLLM takes part in computing geometry.
\crev{Freezing the vision encoder lowers Co3Dv2 AUC@30 from $73.8$ to $61.5$, and freezing the LLM raises the Sintel RPE$_r$ from $1.43$ to $2.40$.}
Only monocular depth, a single-frame task, does not benefit.
We therefore train both parts, adapting the LLM with LoRA.

\begin{table}[t]
\providecommand{\hdrmid}[3]{\smash{\raisebox{\dimexpr(\arraystretch\normalbaselineskip*#1+(\aboverulesep+\belowrulesep+\cmidrulewidth)*#2)/2\relax}{#3}}}%
\definecolor{markgreen}{RGB}{77,153,0}%
\definecolor{markred}{RGB}{153,0,0}%
\providecommand{\cmark}{{\color{markgreen}\usefont{U}{pzd}{m}{n}\symbol{51}}}%
\providecommand{\xmark}{{\color{markred}\usefont{U}{pzd}{m}{n}\symbol{55}}}
\centering
\caption{Ablation on which parts of the MLLM are trained for geometry.
Geometry-only variants are trained from the pretrained base MLLM with the same data and steps (20.7K steps on 64 GPUs).
\cmark\ marks a trained part, and the LLM is trained with LoRA.
\textbf{Bold} marks the best result.}
\label{tab:ablation}
\footnotesize
\setlength{\tabcolsep}{3pt}
\begin{tabular*}{\linewidth}{@{\extracolsep{\fill}}l cc ccc@{}}%
\toprule
& & & Co3Dv2 & Sintel & NYU-v2 \\
\hdrmid{1}{0}{Variant} & \hdrmid{1}{0}{ViT} & \hdrmid{1}{0}{LLM} & AUC$\uparrow$ & RPE$_r\!\downarrow$ & AbsRel$\downarrow$ \\
\midrule
Frozen ViT  & --         & \cmark & 61.5 & 1.509 & 0.084 \\
Frozen LLM  & \cmark & --         & 70.0 & 2.402 & \textbf{0.080} \\
Train both (ours) & \cmark & \cmark & \textbf{73.8} & \textbf{1.431} & 0.089 \\
\bottomrule
\end{tabular*}
\end{table}

\begin{table}[t]
\providecommand{\hdrmid}[3]{\smash{\raisebox{\dimexpr(\arraystretch\normalbaselineskip*#1+(\aboverulesep+\belowrulesep+\cmidrulewidth)*#2)/2\relax}{#3}}}%
\definecolor{markgreen}{RGB}{77,153,0}%
\definecolor{markred}{RGB}{153,0,0}%
\providecommand{\cmark}{{\color{markgreen}\usefont{U}{pzd}{m}{n}\symbol{51}}}%
\providecommand{\xmark}{{\color{markred}\usefont{U}{pzd}{m}{n}\symbol{55}}}
\centering
\caption{Ablation on StreamLink.
The \emph{Train both} variant of \cref{tab:ablation} is continued for 12K steps on 8 GPUs without StreamLink, with StreamLink restricted to the current frame, or with full StreamLink, which starts from a zero output so that all begin from the same model.}
\label{tab:ablation_sl}
\footnotesize
\setlength{\tabcolsep}{2.4pt}
\begin{tabular*}{\linewidth}{@{\extracolsep{\fill}}l cccc@{}}
\toprule
& Co3Dv2 & Sintel & Sintel video & NYU-v2 \\
\hdrmid{1}{0}{Variant} & AUC$\uparrow$ & RPE$_r\!\downarrow$ & AbsRel$\downarrow$ & AbsRel$\downarrow$ \\
\midrule
w/o StreamLink        & 74.0 & 1.497 & 0.380 & 0.090 \\
\crev{w/ StreamLink ($W{=}1$)} & 74.3 & 1.481 & 0.366 & 0.088 \\
w/ StreamLink (ours)  & 74.4 & 1.483 & 0.322 & 0.089 \\
\bottomrule
\end{tabular*}
\vspace{-4mm}
\end{table}

\paragraph{StreamLink.}
StreamLink targets the fine-grained cross-frame details that \crev{become coarse} once the merger compresses each frame for the LLM (\cref{sec:method_gc}).
\Cref{tab:ablation_sl} tests this by continuing the \emph{Train both} variant of \cref{tab:ablation} for 12K steps without StreamLink, with \crev{a window of one frame and no anchor or camera memory}, or with full StreamLink.
\crev{This variant, which already refines the patches and the camera query of each frame, improves all four metrics, \eg Sintel video-depth AbsRel from $0.380$ to $0.366$.}
\crev{Full StreamLink, which links each frame to past frames, further lowers it by $12\%$ to $0.322$, whereas monocular depth on NYU-v2 and camera pose stay on par.}
\crev{StreamLink thus improves the temporal consistency of video depth on Sintel.}
\section{Discussion}
\label{sec:analysis}

\begin{figure*}[t]
\centering
\includegraphics[width=\textwidth]{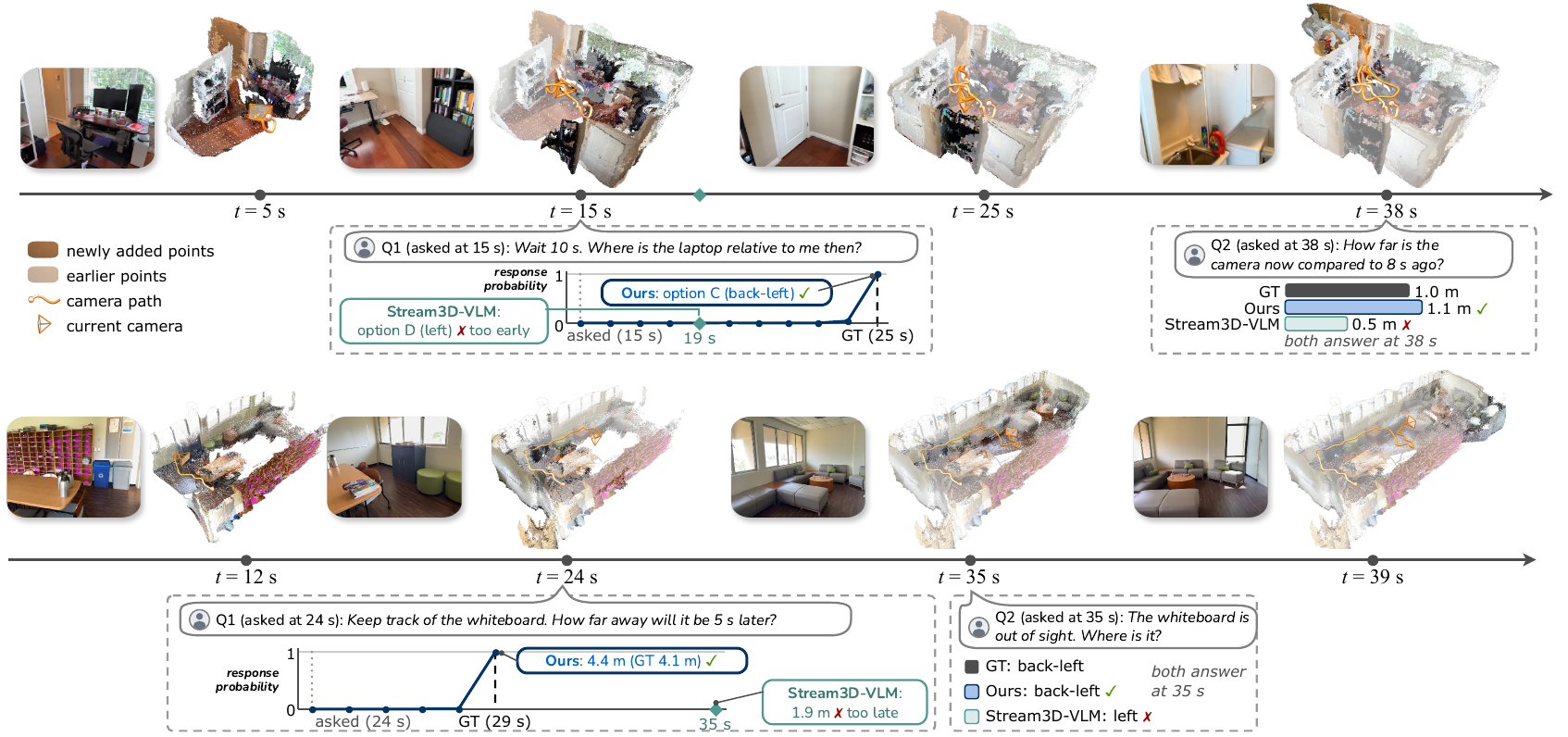}
\captionsetup{skip=4pt}%
\caption{Streaming case studies on Stream3D-Bench.
Point clouds and camera paths are reconstructed online by \ours from its own per-frame depth and pose.
For future questions (Q1), it waits until the queried moment and answers correctly, whereas Stream3D-VLM-4B answers too early (top) or too late (bottom) and answers incorrectly.
Curves show \ours's response probability.}
\label{fig:case_study}
\vspace{-2mm}%
\end{figure*}

\subsection{Geometry for Spatial Understanding}
\label{sec:analysis_geo}

\paragraph{Joint training helps spatial understanding.}
\Cref{tab:ablation_lang} fine-tunes the base MLLM directly (\emph{Base}) or after a first, geometry-only stage (\emph{Geo}) on the same language samples, with or without also supervising geometry (\emph{Joint}).
Learning geometry either way improves spatial understanding, \eg OST-Bench rises from $47.9$ to $53.7$ with \emph{Geo} and to $60.6$ with joint supervision.
The gain persists with the full language data, where \ours outperforms a model fine-tuned on language alone, \eg by $8.1$ on VSI-Bench.
Strong geometry, however, survives only when \emph{Geo} is fine-tuned with joint supervision, as language training alone erases it.
\ours therefore combines geometric training with joint supervision by mixing geometry and language steps.
\crev{Since predicted geometry is never fed back to the LLM, these gains come from geometric supervision during training.}

\begin{table}[t]
\providecommand{\hdrmid}[3]{\smash{\raisebox{\dimexpr(\arraystretch\normalbaselineskip*#1+(\aboverulesep+\belowrulesep+\cmidrulewidth)*#2)/2\relax}{#3}}}%
\definecolor{markgreen}{RGB}{77,153,0}%
\definecolor{markred}{RGB}{153,0,0}%
\providecommand{\cmark}{{\color{markgreen}\usefont{U}{pzd}{m}{n}\symbol{51}}}%
\providecommand{\xmark}{{\color{markred}\usefont{U}{pzd}{m}{n}\symbol{55}}}
\centering
\caption{Ablation on geometry supervision for spatial understanding.
Variants fine-tune the base MLLM directly (\emph{Base}) or after a first, geometry-only training stage (\emph{Geo}) on 100K language samples, with or without supervising geometry on scenes with ground truth (\emph{Joint}).
The last two rows use all 1M language samples: \emph{Base + 1M} fine-tunes on language alone, and \ours{} (full).}
\label{tab:ablation_lang}
\footnotesize
\setlength{\tabcolsep}{3pt}
\begin{tabular*}{\linewidth}{@{\extracolsep{\fill}}l c cc cc@{}}%
\toprule
& & \multicolumn{2}{c}{Understanding} & \multicolumn{2}{c}{Geometry} \\
\cmidrule(lr){3-4} \cmidrule(lr){5-6}
\hdrmid{1}{1}{Setting} & \hdrmid{1}{1}{Joint} & VSI$\uparrow$ & OST$\uparrow$ & Co3Dv2$\uparrow$ & NYU-v2$\downarrow$ \\
\midrule
Base + 100K        & --         & 54.2 & 47.9 & -- & -- \\
Base + 100K        & \cmark & 63.8 & 60.6 & 11.1 & 0.114 \\
Geo + 100K    & --         & 56.0 & 53.7 & 1.6 & 0.156 \\
Geo + 100K    & \cmark & 63.3 & 59.4 & 46.2 & 0.096 \\
\midrule
Base + 1M        & --         & 66.1 & 63.6 & -- & -- \\
\ours{} (ours)   & \cmark & 74.2 & 65.9 & 75.8 & 0.083 \\
\bottomrule
\end{tabular*}
\end{table}

\begin{table}[t]
\providecommand{\hdrmid}[3]{\smash{\raisebox{\dimexpr(\arraystretch\normalbaselineskip*#1+(\aboverulesep+\belowrulesep+\cmidrulewidth)*#2)/2\relax}{#3}}}%
\definecolor{markgreen}{RGB}{77,153,0}%
\definecolor{markred}{RGB}{153,0,0}%
\providecommand{\cmark}{{\color{markgreen}\usefont{U}{pzd}{m}{n}\symbol{51}}}%
\providecommand{\xmark}{{\color{markred}\usefont{U}{pzd}{m}{n}\symbol{55}}}
\centering
\caption{Exploiting the learned geometry.
Both rows fine-tune \ours with the same data and steps, and the second inserts the line rendered from its own camera poses.
On Stream3D-Bench (516 videos), \emph{Cam.} covers camera path, displacement, direction, and rotation, \emph{Desc.} open camera descriptions, \emph{Ctrl} appearance order, appearance time, and counting, and \emph{Obj.} object distances.
Offline benchmarks use only the fine-tuned weights, with no line inserted.}
\label{tab:geo_text}
\footnotesize
\setlength{\tabcolsep}{3pt}
\begin{tabular*}{\columnwidth}{@{\extracolsep{\fill}}l cccc cc@{}}
\toprule
& \multicolumn{4}{c}{Stream3D-Bench} & \multicolumn{2}{c}{Offline} \\
\cmidrule(lr){2-5} \cmidrule(lr){6-7}
\hdrmid{1}{1}{Fine-tuning} & Cam. & Desc. & Ctrl & Obj. & VSI & MC \\
\midrule
w/o text            & 73.6 & 53.6 & 66.4 & 70.3 & 73.9 & 89.2 \\
w/ geometry line    & 78.6 & 74.2 & 66.1 & 70.3 & 74.6 & 89.5 \\
\midrule
$\Delta$            & $+5.0$ & $+20.6$ & $-0.3$ & $0.0$ & $+0.7$ & $+0.3$ \\
\bottomrule
\end{tabular*}
\vspace{-4mm}%
\end{table}

\paragraph{Verbalizing the learned geometry.}
The geometry that \ours learns can further be exploited explicitly.
When a question refers to an earlier moment, a rule turns the camera poses predicted by \ours into one line of text, \eg ``\textit{9s ago: path 2.6\,m, net 1.7\,m at 11 o'clock, turned 70 degrees counter-clockwise}'', which is inserted after the \texttt{<camera>} query of the question frame.
After a brief fine-tuning, this line improves camera-motion questions by $5.0$ over fine-tuning without it, and camera descriptions, which are scored on the quantities stated in the line, by $20.6$, while the other question types and the offline benchmarks are preserved (\cref{tab:geo_text}).
The model combines its own geometry with visual evidence, as on camera motion it beats the rule applied to the same poses ($78.6$ \vs $75.8$).

\subsection{Analysis}
\label{sec:analysis_stream}

\begin{figure}[t]
\centering
\includegraphics[width=\linewidth]{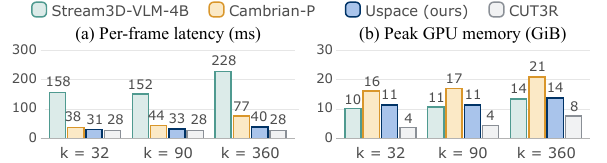}
\captionsetup{skip=4pt}%
\caption{Efficiency along a stream.
Per-frame latency and peak memory on one GPU after $k$ frames of a stream.}
\label{fig:efficiency}
\end{figure}
\paragraph{Efficiency.}
\ours adds only $0.31$B geometry-specific parameters (heads and StreamLink), compared with the $1.2$B-parameter StreamVGGT that Stream3D-VLM runs beside its LLM.
On one H100 GPU, it processes each new frame, including its dense depth and camera pose, $4.7$--$5.7{\times}$ faster than Stream3D-VLM-4B with similar memory, and stays faster than Cambrian-P and close to CUT3R (\cref{fig:efficiency}).
\crev{Its per-frame latency grows only from $31$ to $40$\,ms between frames $32$ and $360$, and its peak memory only from $11$ to $14$\,GiB, as the geo. KV cache and LLM KV cache grows.}

\begin{table}[t]
\centering
\caption{General multimodal understanding ability.}
\label{tab:general}
\footnotesize
\setlength{\tabcolsep}{1.5pt}
\newcommand{\gup}[1]{{\tiny\textcolor[rgb]{0.0,0.50,0.0}{(+#1)}}}
\newcommand{\gdn}[1]{{\tiny\textcolor[rgb]{0.80,0.0,0.0}{($-$#1)}}}
\begin{tabular*}{\columnwidth}{@{\extracolsep{\fill}}l cc cc@{}}
\toprule
& \multicolumn{2}{c}{Video (64 frames)} & \multicolumn{2}{c}{Image} \\
\cmidrule(lr){2-3} \cmidrule(l){4-5}
Method & \begin{tabular}[c]{@{}c@{}}LongVideo\\Bench\end{tabular} & \begin{tabular}[c]{@{}c@{}}Streaming\\Bench\end{tabular} & BLINK & POPE \\
\midrule
Cambrian-P-7B            & 58.6 & 68.3 & 44.9 & 70.1 \\
Stream3D-VLM-4B          & 40.4 & 59.6 & 43.7 & 68.8 \\
Qwen3.5-4B               & 58.5 & 74.6 & 53.6 & 88.7 \\
\textbf{\ours-4B (ours)} & 61.0\gup{2.5} & 74.5\gdn{0.1} & 55.6\gup{2.0} & 87.7\gdn{1.0} \\
\bottomrule
\end{tabular*}
\vspace{-2mm}%
\end{table}
\paragraph{General multimodal ability.}
\ours largely keeps the general ability of its base.
In \cref{tab:general}, it stays within $1.0$ point of Qwen3.5 on StreamingBench~\cite{streamingbench} and POPE~\cite{pope}, surpasses it on LongVideoBench~\cite{longvideobench} and BLINK~\cite{blink}, and scores above the larger Cambrian-P-7B on all four, whereas Stream3D-VLM-4B falls far behind.

\paragraph{Case study.}
In \cref{fig:case_study}, \ours waits until the queried moment to answer questions about the future, whereas Stream3D-VLM-4B answers before the evidence arrives (top) or misses the moment (bottom), and answers incorrectly in both cases.
\ours also answers questions about the past, \eg the displacement over the last 8\,s (top) and the direction of a whiteboard that has left the view (bottom).

\paragraph{Failure cases.}
The main failure is relative pose across very different viewpoints, which limits the ETH3D point maps of \cref{tab:geometry}.
With ground-truth cameras, the ETH3D completeness of \ours improves from $0.847$ to $0.192$, better than the $0.214$ of $\pi^3$, and replacing only the predicted rotations and camera positions recovers $97\%$ of this gain, so \crev{relative pose across large viewpoint changes limits these point maps} \crev{(visualized in the appendix)}.
\section{Conclusion}
\label{sec:conclusion}

We present \ours, a native MLLM that reconstructs a video stream and answers spatial questions in one causal pass, decoding depth and camera pose from its own hidden states.
\crev{Linking frames in its vision encoder further improves video depth.}
The same weights match streaming reconstruction models in camera pose and lead the compared spatial MLLMs in spatial reasoning.
An MLLM thus needs no external 3D module, as its causal pass and key-value cache already act as a streaming reconstructor.
Supervising geometry also improves spatial answers, and the predicted depth and pose make spatial understanding explicit and measurable.
Our study establishes explicit geometry as a native output of streaming MLLMs, a step toward embodied agents that map and reason with one model.

\paragraph{Limitations.} The KV cache of the full-attention layers still grows with the stream, and relative pose across very large viewpoint changes remains the main source of error (\cref{sec:analysis_stream}).
A bounded visual memory and retrieving earlier frames into StreamLink could address these, and since \ours keeps the architecture of its LLM unchanged, stronger native MLLMs can be \crev{swapped in}.

{
    \small
    \bibliographystyle{ieeenat_fullname}
    \bibliography{main}
}

\clearpage
\appendix
\crefalias{section}{appendix}  %
\crefalias{subsection}{subappendix}
\newcounter{arxivpage}
\setcounter{arxivpage}{\value{page}}
\renewcommand{\maketitlesupplementary}{%
  \setcounter{page}{\value{arxivpage}}%
  \twocolumn[\centering\Large\textbf{Appendix}\vspace{1.0em}]}
\renewcommand{\dblfloatpagefraction}{0.8}
\clearpage
\setcounter{page}{1}
\maketitlesupplementary

\section{Training Data}
\label{sec:suppl_data}

\begin{figure}[b]
\centering
\includegraphics[width=\linewidth]{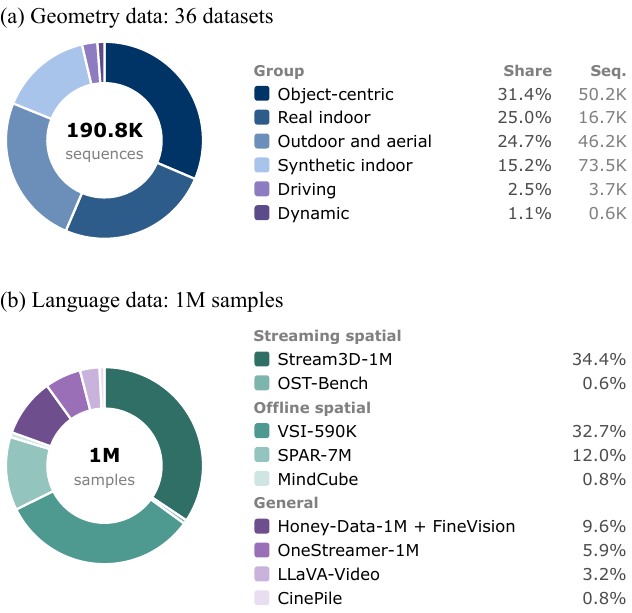}
\captionsetup{skip=4pt}%
\caption{Training data.
(a) Geometry data by group, with the share of sampled sequences and the number of unique sequences.
(b) Language data by source, with the share of the 1M samples.}
\label{fig:suppl_data}
\end{figure}

\paragraph{Geometry data.}
Geometry supervision uses 36 public datasets with camera poses and depth (43 training lists, 190.8K unique sequences):
object-centric captures (Co3Dv2~\cite{co3d}, WildRGB-D~\cite{wildrgbd}, uCO3D~\cite{uco3d}, Kubric~\cite{kubric});
real indoor scans (ScanNet~\cite{scannet}, ScanNet++~\cite{scannetpp} with iPhone and DSLR images, ARKitScenes~\cite{arkitscenes}, CA-1M~\cite{ca1m}, 3RScan~\cite{rio}, Taskonomy~\cite{taskonomy});
synthetic and rendered indoor scenes (Hypersim~\cite{hypersim}, Matterport3D~\cite{matterport3d}, HM3D~\cite{hm3d}, Aria Synthetic Environments~\cite{scenescript}, SceneNet RGB-D~\cite{scenenet}, FlyingIndoors and Infinigen~\cite{infinigen,infinigenindoors});
outdoor and aerial scenes (MegaDepth~\cite{megadepth}, AerialMegaDepth~\cite{aerialmegadepth}, Map-free~\cite{mapfree}, DL3DV~\cite{dl3dv}, BlendedMVS~\cite{blendedmvs}, MatrixCity~\cite{matrixcity}, OmniWorld~\cite{omniworld}, MVS-Synth~\cite{deepmvs}, Unreal4K~\cite{smdnets}, TartanAir~\cite{tartanair}, TartanGround~\cite{tartanground});
driving (Waymo~\cite{waymo}, nuScenes~\cite{nuscenes}, Argoverse~2~\cite{argoverse2}, KITTI-360~\cite{kitti360}, Virtual KITTI~2~\cite{vkitti2});
and dynamic scenes (Dynamic Replica~\cite{dynamicstereo}, PointOdyssey~\cite{pointodyssey}, Spring~\cite{spring}).
The sampling weight of each source is set per group and distributed within a group in proportion to the square root of its number of unique sequences (\cref{fig:suppl_data}a).
Every scene that appears in any evaluation benchmark of \cref{tab:geometry,tab:spatial} and \cref{tab:suppl_video_geometry} is removed from all lists (see \emph{Test-scene exclusion} below).

\paragraph{Language data.}
The 1M language samples (995K exactly, with the shares in \cref{fig:suppl_data}b), each used once, comprise
streaming spatial questions (Stream3D-1M~\cite{stream3dvlm} and the OST-Bench training split~\cite{ostbench}),
offline spatial questions (VSI-590K~\cite{cambrians}, SPAR-7M~\cite{spar}, and the MindCube training split~\cite{mindcube}),
and general data, namely image instructions (Honey-Data-1M~\cite{bee} and FineVision~\cite{finevision}), streaming video interactions (OneStreamer-1M~\cite{onestreamer}), and video questions (LLaVA-Video~\cite{llavavideo} and CinePile~\cite{cinepile}).
The training splits of OST-Bench and MindCube are used in full after the test-scene exclusion below, and every other source is subsampled from its pool, so the pool sizes in \cref{tab:suppl_isolation} exceed the shares in \cref{fig:suppl_data}b.
Half of the OST-Bench samples follow the official multi-round chat format, half of the two- and three-option multiple-choice samples answer with the option text instead of the letter, and streaming samples hold up to 64 frames.
Samples of Stream3D-1M, SPAR-7M, and VSI-590K on ScanNet, ScanNet++, CA-1M, Structured3D~\cite{structured3d}, and Hypersim scenes also supervise the geometry of their frames with the ground truth of these scenes.

\begin{table}[t]
\centering
\caption{Test-scene exclusion.
Training sources that share scenes with a benchmark of \cref{tab:spatial}, with their size before and after removal.
For language data, these are the pools from which the 1M samples are drawn.}
\label{tab:suppl_isolation}
\footnotesize
\setlength{\tabcolsep}{3pt}
\begin{tabular*}{\columnwidth}{@{\extracolsep{\fill}}l l r r@{}}
\toprule
Training source & Shared with & Before & After \\
\midrule
\multicolumn{4}{@{}l}{\emph{Geometry data (scenes)}} \\
ScanNet               & OST, MindCube & 1,198     & 942 \\
CA-1M                 & MindCube      & 2,854     & 2,845 \\
Matterport3D (houses) & OST           & 58        & 46 \\
WildRGB-D             & MindCube      & 22,899    & 22,865 \\
\midrule
\multicolumn{4}{@{}l}{\emph{Language data (samples)}} \\
Stream3D-1M           & OST, MindCube & 1,026,478 & 964,820 \\
VSI-590K              & all four      & 590,667   & 570,930 \\
OST-Bench train       & all four      & 6,390     & 6,353 \\
MindCube train        & MindCube, OST & 10,000    & 7,990 \\
\bottomrule
\end{tabular*}
\end{table}

\paragraph{Test-scene exclusion.}
Several training sources are built on the same scans as the evaluation benchmarks.
We therefore match scenes by the underlying capture rather than by file name, \ie by ScanNet room including all its rescans, by ARKitScenes visit including all its videos, which also covers CA-1M, and by Matterport3D house, ScanNet++ scene, and WildRGB-D scene, and remove every match from the training data.
MindCube training questions that share images with MindCube-Tiny are dropped as well.
\Cref{tab:suppl_isolation} lists the sources that lose data, and the other sources, including ScanNet++, share no scene with the benchmarks.
The ScanNet, ScanNet++, ARKitScenes, and CA-1M scenes of VSI-Bench and Stream3D-Bench belong to the validation and test splits of these datasets, whereas our geometry lists are built from the training splits, so the geometry sources lose scenes only to OST-Bench and MindCube, which also draw on training-split captures.
For the geometry benchmarks, the Co3Dv2 evaluation sequences and the ScanNet-v2 test scenes of the video benchmarks do not occur in any training list, the Virtual KITTI~2 clone of a KITTI evaluation drive is removed, and Sintel, NYU-v2, ETH3D, 7-Scenes, and TUM-dynamics are not used for training.
After filtering, a final check of all 43 geometry lists and every language source finds no identifier of the evaluation sets.

\section{Implementation Details}
\label{sec:suppl_impl}

\paragraph{Windows.}
A training window has $n \in \{2, 4, 8, 16, 32\}$ frames, and each geometry step draws $n$ with relative weights $1{:}2{:}3{:}10{:}15$, so that $81\%$ of the frames come from windows with $n \ge 16$.
A window is either temporally ordered with a random stride, or a co-visible or sparse subset of a sequence fed in random order; short sequences are used as they are, without repeating frames.
Each GPU processes $64/n$ windows of the same length per geometry step, \ie at most 64 frames since short sequences are not padded, and the model sees about 86M geometry frames over the 41K training steps, during which the share of GPUs that process geometry decays from $95\%$ to $30\%$.

\paragraph{Input format.}
Every video frame is resized to at most $512^2$ pixels in training and inference alike.
Frames of a stream are fed as separate images, which the image processor repeats to fill the two-frame temporal patch of the vision encoder.
Offline videos keep the native video template with its timestamps, and every frame is repeated together with its timestamp, so that each temporal patch again holds a single frame.
Multi-image inputs of SPAR and MindCube use $480^2$ pixels per image, the official setting of MindCube.

\paragraph{StreamLink.}
StreamLink has 4 blocks at width 1024, copied from blocks 20--23 of the 24-block vision encoder, and a window of $W{=}8$ frames.
The StreamLink camera token $\mathbf{q}_t$ has one embedding for the first frame and a shared one for later frames.
Patches keep the 2D rotary positions of the vision encoder, and a learnable key offset per role (anchor, window age, camera memory) tells the blocks where each key comes from.
The role offsets are added to the keys and are zero at initialization; implementing roles as key offsets instead of an additive attention mask keeps the fused attention kernels available.
The auxiliary pose head ($\mathcal{L}_{\mathrm{aux}}$ in \cref{eq:loss}) is Linear--GELU--Linear on the layer-normalized $\tilde{\mathbf{q}}_t$, trained with the camera loss of the main head without its pairwise term and weight $0.3$; the reported pose is always decoded from the LLM.
StreamLink has 55M parameters; the copied blocks use a learning rate of $2{\times}10^{-5}$ and the new parameters $2{\times}10^{-4}$.
The output projection $\mathbf{Z}$ and the camera projection $\mathbf{Z}_c$ are the only zero-initialized projections, so the gradients of all other StreamLink parameters are nonzero after the first update.
The gradient of $\mathbf{Z}_c$ passes through the RMSNorm of a near-zero \texttt{<camera>} input row and is large early in training; we therefore clip it as a separate parameter group.

\paragraph{Heads and losses.}
The camera head projects the 2560-d output of \texttt{<camera>} to 2048 dimensions and applies a four-layer transformer trunk with adaptive layer normalization and iterative refinement, causal over frames, predicting a 9-d encoding (translation, quaternion, field of view).
The scale head is LayerNorm--Linear--GELU--Linear on the same projected feature, with the output bias initialized to the mean $\log \sigma_0$ of the metric sources.
The DPT depth head reads the hidden states of the visual tokens from the full-attention layers 8, 16, and 24 and from the last layer of the LLM.
The anchor scale $\sigma_0$ is capped at $50$\,m, and the depth head normalizes its prediction by the same statistic $\hat{\sigma}_0$ of its first-frame prediction without any ground-truth mask, so that the depth loss does not depend on absolute scale.
The depth loss includes a scale regularizer of weight $0.05$ on the self-normalized prediction.
Besides the per-frame pose loss of VGGT~\cite{vggt} with a sign-invariant quaternion term, the camera loss includes a pairwise term on relative rotations (geodesic angle) and relative translation directions (cosine) over all frame pairs in a window.
Together with the 55M of StreamLink, the camera head (221M), the depth head (35M), and the scale head (1M) make up the 0.31B geometry-specific parameters.
The state tokens of the streaming dialogue are three reserved vocabulary entries with trainable input and output embeddings, and their focal loss uses $\gamma{=}2$ with class weights inversely proportional to the state frequencies in the batch~\cite{streamo}.
Gradients are clipped per parameter group with thresholds calibrated from the 95th percentile of the group norms in a short run ($6.0$ for LoRA, $44$ for the camera head, $4.1$ for the depth head, $29.6$ for the scale head, $20$ and $130$ for the copied and new StreamLink parameters, $100$ for $\mathbf{Z}_c$, $190$ for the \texttt{<camera>} embeddings, and $730$ for the vision encoder).

\paragraph{Optimization.}
We train for 41K steps on 64 NVIDIA H100 (80\,GB) GPUs, with about 1.66M per-GPU geometry steps and the 995K language samples seen once.
We use AdamW without weight decay, with a learning rate of $10^{-4}$ for the rank-16 LoRA adapters ($\alpha{=}32$, dropout $0.05$), $2{\times}10^{-4}$ for the camera and scale heads and the new StreamLink parameters, $10^{-4}$ for the depth head, $2{\times}10^{-5}$ for the copied StreamLink blocks, and $10^{-5}$ for the vision encoder, which is unfrozen after the first 710 steps and ramped up over the next 360.
The learning rate warms up linearly over 180 steps and decays linearly to zero over the last quarter of training.
Trainable parameters are master-weighted in fp32 with bf16 autocast.
The pose loss weights translation, rotation, and field of view by $5$, $10$, and $0.5$, and the pairwise term weights relative rotation and translation direction by $2.0$ and $0.5$.

\paragraph{\ours-9B.}
\ours-9B is built on Qwen3.5-9B, whose vision encoder has 27 blocks of width 1152 and whose LLM has 32 layers of width 4096 with the same pattern of full and linear attention.
StreamLink therefore copies blocks 23--26 of the vision encoder, and the camera head projects the 4096-d output of \texttt{<camera>}.
Data, schedule, and all hyper-parameters are those of the 4B model.

\section{Evaluation Details}
\label{sec:suppl_eval}

\paragraph{Geometry benchmarks.}
For Co3Dv2, every method is evaluated on all 51 categories (2,508 test sequences) with the same frozen map of ten randomly ordered views per sequence and the same scoring script, and pose accuracy is reported as RRA and RTA at $30^\circ$ and as AUC at $30^\circ$.
Monocular depth uses one image per prediction with per-image scale alignment, on the 643 Sintel frames and the 654 NYU-v2 test images.
Point maps use predicted cameras and geometry, keyframes every 5 images on the 13 ETH3D scenes and every 40 images on the 18 7-Scenes test sequences, and Umeyama Sim(3) alignment with ICP refinement; accuracy and completeness are mean distances.
Video depth uses one scale-and-shift alignment per sequence.
KITTI follows the MonST3R~\cite{monst3r} preprocessing used by the released video-depth benchmark, with 13 validation driving sequences of 1,269 uncropped left-camera frames and annotated depth.
ScanNet uses the 100 test scenes of ScanNet-v2 with 90 frames each (every third of the first 270 frames)~\cite{monst3r,cut3r} and the sensor depth as ground truth, for both video depth and video pose; frames whose ground-truth pose is invalid are excluded from pose scoring.
We use identical video-depth frame lists and alignment settings for all methods, retaining each model's native image preprocessing and offline or streaming inference.
Video pose reports Sim(3)-aligned ATE and rotational RPE in degrees on the same 14 Sintel sequences (643 frames), eight TUM-dynamics sequences (720 frames), and 100 ScanNet sequences (9,000 frames), averaged over sequences.

\paragraph{Compared geometry methods.}
We run every model with its official checkpoint and default inference in the same scoring harness, using frozen input manifests; our CUT3R run matches its published monocular-depth, point-map, and video-pose results.
VGGT and $\pi^3$ run through the harness's own model interfaces, which resize inputs to a width of 504 pixels without cropping (instead of VGGT's 518-pixel center crop), and their monocular-depth results match those reported by G$^2$VLM~\cite{g2vlm} to within 0.003 AbsRel.
G$^2$VLM uses the released G2VLM-2B-MoT checkpoint and reconstructs each complete sequence jointly.
Cambrian-P uses the released 7B-Mix-MA checkpoint in streaming mode, with the language-model cache enabled and the camera head recomputed on each observed prefix.
GeoVR-$\Omega$-4B ($^\ast$ in \cref{tab:geometry,tab:suppl_video_geometry}) is evaluated with its pretrained geometry heads, without teachers; it reads each complete sequence at once and predicts its scale from the full sequence, so we list it as offline.
DepthVLM is a single-image model, so its video depth is predicted frame by frame with the setting of its monocular columns.

\begin{table*}[t]
\providecommand{\hdrmid}[3]{\smash{\raisebox{\dimexpr(\arraystretch\normalbaselineskip*#1+(\aboverulesep+\belowrulesep+\cmidrulewidth)*#2)/2\relax}{#3}}}%
\definecolor{markgreen}{RGB}{77,153,0}%
\definecolor{markred}{RGB}{153,0,0}%
\providecommand{\cmark}{{\color{markgreen}\usefont{U}{pzd}{m}{n}\symbol{51}}}%
\providecommand{\xmark}{{\color{markred}\usefont{U}{pzd}{m}{n}\symbol{55}}}
\centering
\caption{Video depth and pose on all benchmarks.
The video columns of \cref{tab:geometry} with Sintel video depth and TUM-dynamics video pose added. Markers as in \cref{tab:geometry}.}
\label{tab:suppl_video_geometry}
\footnotesize
\setlength{\tabcolsep}{8.35pt}%
\begin{tabular}{l c ccc ccc}
\toprule
& & \multicolumn{3}{c}{Video depth} & \multicolumn{3}{c}{Video pose} \\
\cmidrule(lr){3-5} \cmidrule(lr){6-8}
& & ScanNet & Sintel & KITTI & ScanNet & Sintel & TUM-dyn. \\
\hdrmid{2}{1}{Method} & \hdrmid{2}{1}{Online}
& AbsRel$\downarrow$\,/\,$\delta_1\!\uparrow$ & AbsRel$\downarrow$\,/\,$\delta_1\!\uparrow$ & AbsRel$\downarrow$\,/\,$\delta_1\!\uparrow$
& ATE$\downarrow$\,/\,RPE$_r\!\downarrow$ & ATE$\downarrow$\,/\,RPE$_r\!\downarrow$ & ATE$\downarrow$\,/\,RPE$_r\!\downarrow$ \\
\midrule
\multicolumn{8}{l}{\textit{Reconstruction models without language}} \\
VGGT & \xmark & 0.026\,/\,0.985 & 0.230\,/\,0.679 & 0.052\,/\,0.968 & 0.037\,/\,0.397 & 0.167\,/\,0.491 & 0.012\,/\,0.311 \\
$\pi^3$ & \xmark & 0.018\,/\,0.993 & 0.211\,/\,0.727 & 0.037\,/\,0.985 & 0.032\,/\,0.359 & 0.073\,/\,0.277 & 0.014\,/\,0.312 \\
CUT3R & \cmark & 0.060\,/\,0.965 & 0.535\,/\,0.558 & 0.111\,/\,0.883 & 0.096\,/\,0.627 & 0.203\,/\,0.631 & 0.049\,/\,0.450 \\
StreamVGGT & \cmark & 0.054\,/\,0.971 & 0.263\,/\,0.614 & 0.164\,/\,0.720 & 0.049\,/\,0.497 & 0.232\,/\,0.711 & 0.027\,/\,0.318 \\
\midrule
\multicolumn{8}{l}{\textit{MLLMs that output geometry}} \\
G$^2$VLM-2B & \xmark & 0.062\,/\,\textbf{0.972} & \textbf{0.274}\,/\,\textbf{0.591} & 0.123\,/\,0.858 & 0.138\,/\,1.383 & 0.285\,/\,1.452 & 0.138\,/\,0.689 \\
GeoVR-$\Omega$-4B$^\ast$ & \xmark & 0.096\,/\,0.914 & 0.380\,/\,0.511 & 0.242\,/\,0.548 & 0.191\,/\,4.163 & 0.393\,/\,4.194 & 0.143\,/\,1.921 \\
DepthVLM-4B & \xmark & 0.103\,/\,0.899 & 0.479\,/\,0.460 & 0.085\,/\,0.930 & -- & -- & -- \\
Cambrian-P-7B & \cmark & -- & -- & -- & 0.075\,/\,0.906 & 0.311\,/\,2.647 & 0.058\,/\,0.658 \\
\oursrow
\textbf{\ours-4B (ours)} & \cmark & \textbf{0.056}\,/\,0.964 & 0.322\,/\,0.590 & 0.077\,/\,\textbf{0.944} & 0.065\,/\,\textbf{0.767} & \textbf{0.168}\,/\,\textbf{0.699} & 0.056\,/\,0.669 \\ %
\oursrow
\textbf{\ours-9B (ours)} & \cmark & 0.057\,/\,0.967 & 0.314\,/\,0.567 & \textbf{0.076}\,/\,0.941 & \textbf{0.064}\,/\,0.772 & 0.179\,/\,\textbf{0.699} & \textbf{0.051}\,/\,\textbf{0.625} \\ %
\bottomrule
\end{tabular}
\end{table*}
\paragraph{Spatial benchmarks and compared methods.}
OST-Bench~\cite{ostbench} asks multi-turn questions over an agent's incremental exploration of a scene, and Stream3D-Bench~\cite{stream3dvlm} asks backward, real-time, and forward questions.
Stream3D-Bench additionally scores answer timing, where an answer given before the required evidence has appeared scores zero and later answers are discounted exponentially with their delay.
\ours reads every input causally, and on VSI-Bench and MindCube-Tiny the question follows the last frame.
All models are evaluated by us with each model's official inference code and the official protocol of each benchmark (\cref{sec:suppl_spatial}); where a paper reports the same setting, our numbers reproduce it (\eg VSI-Bench 67.1 \vs 67.3 for SenseNova-SI-1.5 and 61.2 \vs 60.9 for VLM-3R, OST-Bench 43.3 \vs 42.9 for VLM-3R, and VSI-Bench 68.9 \vs 69.0 for GeoVR-$\Omega$ with its own 128-frame evaluation).
SenseNova-SI-1.5 uses the released SenseNova-SI-1.5-InternVL3-8B checkpoint.
Four models need small adaptations of their official code.
Stream3D-VLM has no multi-turn chat, so each OST-Bench round receives all images observed so far and only its own question.
VLM-3R wraps a single turn, so on OST-Bench each round adds its images as one video and keeps the earlier answers in the dialogue, and on Stream3D-Bench it samples 32 frames, the setting of its official wrapper.
Spatial-MLLM receives the multi-image inputs of MindCube-Tiny and OST-Bench through its official VGGT image path.
GeoVR-$\Omega$ answers with its geometry heads switched off, as in its official evaluation, and skips the collection of video features for these heads on the image-only inputs of MindCube-Tiny and OST-Bench.
On Stream3D-Bench it answers almost every open-ended question with a single number, which the judge scores as wrong.
G$^2$VLM answers MindCube-Tiny, whose questions come with two to four views, in the expected format ($90.6\%$ of its responses are a single option letter).
On the longer videos of VSI-Bench and Stream3D-Bench, only $0.7\%$ and $0.8\%$ of its responses follow the answer format, and most of the others repeat a phrase such as ``From the new new new'', so lenient parsing raises its scores only to 0.5 and 2.3.
\paragraph{Lenient answer parsing.}
Spatial-MLLM, G$^2$VLM, and Stream3D-VLM mostly answer outside the official format, \eg ``\texttt{<json>A</json>}'' or ``\texttt{1.0, I was at ...}'' on OST-Bench, and Qwen3.5 writes the choices of Stream3D-Bench as ``(C)''.
We score the affected benchmarks of these models ($^\S$ in \cref{tab:spatial}) with the official scorers after a lenient parsing step that changes only answers the official parser cannot use.
It removes wrapping tags, reads a numerical answer as the first number in the response, and reads an option letter at the start of the response as the option at that position.
With the official parser alone, Spatial-MLLM, G$^2$VLM, and Stream3D-VLM score 15.7, 16.6, and 18.4 on OST-Bench, and G$^2$VLM scores 0.0 on VSI-Bench and 0.1 on Stream3D-Bench.
For every other model, lenient parsing changes OST-Bench by at most 0.4, Stream3D-Bench by at most 0.1, and VSI-Bench not at all, so their official scores are kept.

\paragraph{General ability.}
\Cref{tab:general} uses the LongVideoBench~\cite{longvideobench} validation set without subtitles (1,337 questions) and the real-time visual understanding set of StreamingBench~\cite{streamingbench} (2,498 questions), with the prompts and scoring of each benchmark's evaluation code.
On LongVideoBench, the answer of a model is the first option letter in its reply.
Every model receives the same 64 frames per question at up to $360{\times}420$ pixels, sampled uniformly over the whole video on LongVideoBench and over the video up to the question time on StreamingBench.
Qwen3.5, Cambrian-P, and Stream3D-VLM answer from these frames with their official inference code.
On StreamingBench, \ours is fed the same frames one by one with their timestamps through its streaming inference and answers at the last frame.
The image benchmarks are the BLINK~\cite{blink} validation set (1,901 questions, mean over its 14 tasks) and POPE~\cite{pope} (9,000 questions, mean F1 over its three splits).
Qwen3.5 and \ours read each image as at most 1,280 visual tokens, Cambrian-P and Stream3D-VLM use their official image preprocessing, and Qwen3.5 answers in its non-thinking mode with up to 8,192 new tokens.

\section{Full Results on Video Geometry}
\label{sec:suppl_video}

\cref{tab:suppl_video_geometry} reports video depth and pose on all benchmarks, adding Sintel video depth and TUM-dynamics video pose to \cref{tab:geometry}.
On the two added benchmarks, \ours has the lowest TUM-dynamics ATE among the MLLMs and stays behind CUT3R and StreamVGGT ($0.056$ against $0.049$ and $0.027$), and its Sintel video depth is behind StreamVGGT and the offline G$^2$VLM (AbsRel of $0.322$ against $0.263$ and $0.274$).

\paragraph{Metric geometry.}
The scale head converts the normalized depth and camera translation of every frame into meters, using only the frames observed so far, so \ours also outputs metric geometry.
\Cref{tab:suppl_metric} evaluates this output without scale alignment, with the ATE computed after a rigid alignment only.
On ScanNet, the predicted trajectory scale is within $25\%$ of the ground truth for $94\%$ of the sequences, against $80\%$ for CUT3R, and this ATE is $0.077$\,m against $0.121$\,m.
Unaligned ScanNet video depth reaches an AbsRel of $0.069$, close to the $0.056$ obtained with per-sequence alignment in \cref{tab:geometry}.

\begin{table}[t]
\providecommand{\hdrmid}[3]{\smash{\raisebox{\dimexpr(\arraystretch\normalbaselineskip*#1+(\aboverulesep+\belowrulesep+\cmidrulewidth)*#2)/2\relax}{#3}}}%
\definecolor{markgreen}{RGB}{77,153,0}%
\definecolor{markred}{RGB}{153,0,0}%
\providecommand{\cmark}{{\color{markgreen}\usefont{U}{pzd}{m}{n}\symbol{51}}}%
\providecommand{\xmark}{{\color{markred}\usefont{U}{pzd}{m}{n}\symbol{55}}}
\centering
\caption{Metric geometry without scale alignment.
Predictions are compared with ground truth in meters without any scale fit, and the ATE uses a rigid alignment only.
NYU-v2 depth uses single images, and ScanNet uses the 100 video-pose sequences of \cref{tab:geometry}.
\emph{Scale} is the ratio between the ground-truth and the predicted trajectory size ($1$ is exact), given as the median and as the share of sequences within $10\%$ and $25\%$.}
\label{tab:suppl_metric}
\footnotesize
\setlength{\tabcolsep}{2.91pt}%
\begin{tabular}{l cc cccc}
\toprule
& \multicolumn{2}{c}{NYU-v2 depth} & \multicolumn{4}{c}{ScanNet video pose} \\
\cmidrule(lr){2-3} \cmidrule(lr){4-7}
\hdrmid{1}{1}{Method} & AbsRel$\downarrow$ & $\delta_1\!\uparrow$ & Scale & ${\le}10\%\!\uparrow$ & ${\le}25\%\!\uparrow$ & ATE$\downarrow$ \\
\midrule
CUT3R~\cite{cut3r} & 0.122 & 0.878 & 0.94 & 40\% & 80\% & 0.121 \\
\oursrow
\textbf{\ours-4B (ours)} & \textbf{0.111} & \textbf{0.898} & \textbf{1.02} & \textbf{62\%} & \textbf{94\%} & \textbf{0.077} \\
\bottomrule
\end{tabular}
\end{table}

\begin{table*}[t]
\providecommand{\hdrmid}[3]{\smash{\raisebox{\dimexpr(\arraystretch\normalbaselineskip*#1+(\aboverulesep+\belowrulesep+\cmidrulewidth)*#2)/2\relax}{#3}}}%
\definecolor{markgreen}{RGB}{77,153,0}%
\definecolor{markred}{RGB}{153,0,0}%
\providecommand{\cmark}{{\color{markgreen}\usefont{U}{pzd}{m}{n}\symbol{51}}}%
\providecommand{\xmark}{{\color{markred}\usefont{U}{pzd}{m}{n}\symbol{55}}}
\centering
\caption{VSI-Bench, per task (5,130 questions; Debiased: the 2,362-question subset~\cite{cambrians}).
Numerical-answer tasks are scored by mean relative accuracy, multiple-choice tasks by accuracy; Avg is the macro average over the eight tasks.
All models use 32 uniformly sampled frames, the setting of \cref{tab:spatial}.
Markers as in \cref{tab:spatial}.}
\label{tab:suppl_vsi}
\setlength{\tabcolsep}{4pt}
\resizebox{\linewidth}{!}{%
\begin{tabular}{l c cc cccc cccc}
\toprule
& & & & \multicolumn{4}{c}{Numerical answer} & \multicolumn{4}{c}{Multiple choice} \\
\cmidrule(lr){5-8} \cmidrule(lr){9-12}
\hdrmid{1}{1}{Method} & \hdrmid{1}{1}{Size} & \hdrmid{1}{1}{Avg} & \hdrmid{1}{1}{Debiased} & Obj.\ Count & Abs.\ Dist. & Obj.\ Size & Room Size & Rel.\ Dist. & Rel.\ Dir. & Route Plan & Appr.\ Order \\
\midrule
\multicolumn{12}{l}{\textit{General MLLMs}} \\
Qwen2.5-VL~\cite{qwen25vl}    & 7B & 36.9 & 32.3 & 42.9 & 21.7 & 49.3 & 37.8 & 37.6 & 39.0 & 32.0 & 34.6 \\
Qwen3-VL~\cite{qwen3vl}       & 4B & 54.7 & 48.3 & 63.6 & 44.3 & 74.3 & 60.5 & 53.1 & 47.0 & 32.5 & 62.3 \\
Qwen3.5~\cite{qwen35}         & 4B & 54.4 & 46.2 & 49.5 & 39.0 & 67.2 & 55.1 & 58.3 & 60.4 & 37.1 & 68.4 \\
\midrule
\multicolumn{12}{l}{\textit{Offline spatial MLLMs}} \\
Cambrian-S~\cite{cambrians}   & 7B & 63.5 & 55.4 & 70.5 & 45.0 & 72.7 & 68.0 & 66.2 & 69.1 & 41.8 & 74.8 \\
VST~\cite{vst}                & 7B & 56.3 & 49.8 & 66.6 & 41.9 & 71.1 & 62.3 & 51.3 & 50.5 & 44.3 & 62.1 \\
SenseNova-SI-1.5~\cite{sensenovasi} & 8B & 67.1 & 60.8 & 71.1 & 53.9 & 72.1 & 66.7 & 68.2 & 81.4 & 45.4 & 77.8 \\
Spatial-MLLM~\cite{spatialmllm} & 4B & 48.4 & 41.8 & 67.0 & 35.0 & 64.6 & 44.2 & 43.0 & 47.3 & 34.5 & 51.9 \\
VLM-3R~\cite{vlm3r}                  & 7B & 61.2 & 56.0 & 70.4 & 49.2 & 69.3 & 67.9 & 65.2 & 80.1 & 45.9 & 41.7 \\
G$^2$VLM~\cite{g2vlm}         & 2B & 0.5$^\S$  & 0.5$^\S$  & 2.8  & 1.1  & 0.0  & 0.3  & 0.0  & 0.0  & 0.0  & 0.0  \\ %
GeoVR-$\Omega$~\cite{geovr}  & 4B & 64.3 & 59.4 & 63.8 & 48.7 & 74.4 & 66.9 & 64.4 & 76.1 & 44.8 & 75.1 \\ %
DepthVLM~\cite{depthvlm}     & 4B & 49.9 & 44.0 & 58.3 & 36.7 & 70.1 & 53.3 & 48.5 & 43.4 & 30.9 & 57.9 \\ %
\midrule
\multicolumn{12}{l}{\textit{Streaming spatial MLLMs}} \\
Spatial-TTT~\cite{spatialttt} & 2B & 59.9 & 55.3 & 63.2 & 42.7 & 69.2 & 58.9 & 59.6 & 72.1 & 46.9 & 66.3 \\
Stream3D-VLM~\cite{stream3dvlm} & 4B & 50.7 & 39.6 & 64.1 & 30.9 & 64.5 & 48.4 & 48.6 & 49.6 & 40.7 & 58.9 \\
Cambrian-P~\cite{cambrianp}   & 7B & 67.2 & 60.8 & 71.3 & 53.2 & 74.6 & 53.4 & 70.1 & 84.1 & \textbf{48.5} & 82.4 \\
\oursrow
\textbf{\ours (ours)}                & 4B & \textbf{74.2} & \textbf{68.2} & \textbf{76.2} & \textbf{63.9} & 77.3 & \textbf{80.7} & \textbf{75.8} & 88.7 & 45.4 & 86.1 \\ %
\oursrow
\textbf{\ours (ours)}                & 9B & 74.0 & 67.6 & 75.3 & 62.8 & \textbf{77.4} & 80.4 & 73.8 & \textbf{89.9} & 45.9 & \textbf{86.7} \\ %
\bottomrule
\end{tabular}}
\end{table*}

\begin{table*}[t]
\providecommand{\hdrmid}[3]{\smash{\raisebox{\dimexpr(\arraystretch\normalbaselineskip*#1+(\aboverulesep+\belowrulesep+\cmidrulewidth)*#2)/2\relax}{#3}}}%
\definecolor{markgreen}{RGB}{77,153,0}%
\definecolor{markred}{RGB}{153,0,0}%
\providecommand{\cmark}{{\color{markgreen}\usefont{U}{pzd}{m}{n}\symbol{51}}}%
\providecommand{\xmark}{{\color{markred}\usefont{U}{pzd}{m}{n}\symbol{55}}}
\centering
\caption{OST-Bench, per category and answer format (official multi-round protocol, 9,528 questions).
Categories: agent state (A.\ State), agent visible information (A.\ Info) and agent--object spatial relationship (AO.);
formats: judgement, temporal localization, counting and estimation.
Avg is the official mean over the eight category--format combinations that occur~\cite{ostbench} (two for A.\ State, three for A.\ Info and three for AO.), so it is not the mean of the columns shown. Markers as in \cref{tab:spatial}.}
\label{tab:suppl_ost}
\footnotesize
\setlength{\tabcolsep}{13.03pt}%
\begin{tabular}{l c c ccc cccc}
\toprule
& & & \multicolumn{3}{c}{Category} & \multicolumn{4}{c}{Answer format} \\
\cmidrule(lr){4-6} \cmidrule(lr){7-10}
\hdrmid{1}{1}{Method} & \hdrmid{1}{1}{Size} & \hdrmid{1}{1}{Avg} & A.\ State & A.\ Info & AO. & JUD. & TEMP. & CNT. & EST. \\
\midrule
Qwen2.5-VL~\cite{qwen25vl}                & 7B & 40.4 & 43.0 & 51.5 & 29.3 & 50.4 & 33.8 & 60.0 & 22.7 \\
Qwen3-VL~\cite{qwen3vl}                   & 4B & 48.9 & 50.2 & 64.1 & 34.9 & 57.3 & 37.0 & 66.0 & 38.2 \\
Qwen3.5~\cite{qwen35}                     & 4B & 46.9 & 46.6 & 68.0 & 31.0 & 61.0 & 37.3 & 58.1 & 29.0 \\
\midrule
Cambrian-S~\cite{cambrians}               & 7B & 41.3 & 37.2 & 58.5 & 32.1 & 53.9 & 37.8 & 61.0 & 20.5 \\
VST~\cite{vst}                            & 7B & 43.7 & 43.0 & 58.1 & 33.5 & 54.8 & 34.4 & 61.6 & 28.8 \\
SenseNova-SI-1.5~\cite{sensenovasi}           & 8B & 37.8 & 40.1 & 52.9 & 30.9 & 56.9 & 31.3 & 22.3 & 24.0 \\
Spatial-MLLM~\cite{spatialmllm}           & 4B & 27.4$^\S$ & 33.0 & 37.6 & 19.7 & 43.0 & 10.7 & 30.2 & 18.7 \\ %
VLM-3R~\cite{vlm3r}                       & 7B & 43.3 & 39.0 & 58.5 & 35.4 & 53.7 & 35.8 & 53.0 & 31.2 \\
G$^2$VLM~\cite{g2vlm}                     & 2B & 20.3$^\S$ & 27.5 & 27.7 & 17.4 & 41.8 & 10.2 & 5.1 & 6.1 \\ %
GeoVR-$\Omega$~\cite{geovr}               & 4B & 32.9 & 40.0 & 38.8 & 27.0 & 48.2 & 21.3 & 32.1 & 20.6 \\ %
DepthVLM~\cite{depthvlm}                 & 4B & 42.1 & 45.9 & 52.9 & 33.0 & 52.4 & 28.0 & 59.7 & 34.0 \\ %
\midrule
Spatial-TTT~\cite{spatialttt}        & 2B & 28.4 & 26.1 & 39.4 & 24.3 & 46.6 & 25.7 & 24.8 & 4.7 \\
Stream3D-VLM~\cite{stream3dvlm}           & 4B & 33.1$^\S$ & 31.0 & 43.3 & 26.9 & 46.1 & 29.6 & 33.3 & 14.2 \\ %
Cambrian-P~\cite{cambrianp}               & 7B & 39.6 & 36.6 & 56.7 & 31.0 & 53.6 & 36.7 & 47.3 & 20.8 \\
\midrule
\oursrow
\textbf{\ours (ours)}          & 4B & 65.9 & \textbf{64.4} & 80.6 & 54.0 & 77.4 & 51.7 & \textbf{76.8} & 52.7 \\ %
\oursrow
\textbf{\ours (ours)}          & 9B & \textbf{66.3} & 62.6 & \textbf{82.4} & \textbf{54.9} & \textbf{77.7} & \textbf{52.2} & \textbf{76.8} & \textbf{53.7} \\ %
\bottomrule
\end{tabular}
\end{table*}

\begin{table*}[t]
\providecommand{\hdrmid}[3]{\smash{\raisebox{\dimexpr(\arraystretch\normalbaselineskip*#1+(\aboverulesep+\belowrulesep+\cmidrulewidth)*#2)/2\relax}{#3}}}%
\definecolor{markgreen}{RGB}{77,153,0}%
\definecolor{markred}{RGB}{153,0,0}%
\providecommand{\cmark}{{\color{markgreen}\usefont{U}{pzd}{m}{n}\symbol{51}}}%
\providecommand{\xmark}{{\color{markred}\usefont{U}{pzd}{m}{n}\symbol{55}}}
\centering
\caption{Stream3D-Bench, per response mode and answer type: Backward Tracing, Realtime Perception and Forward Response, each with numerical (NA, mean relative accuracy), multiple-choice (MCA, accuracy) and open-ended answers (OEA, GPT-4o judge).
Avg is the mean of the nine cells; ATA is the answer-timing accuracy.
\ours and Stream3D-VLM follow the streaming protocol at 1\,fps, and all other models use the offline adaptation of~\cite{stream3dvlm} (the full video plus the query time), which also shows a model the frames after the query.
For Qwen3.5, $^\S$ is the reading of choices written as ``(C)'' as ``C'' before the official parser (scored as is, its MCA cells are 1.3 / 0.0 / 0.0 and Avg is 18.1).
Markers as in \cref{tab:spatial}.}
\label{tab:suppl_stream3d}
\footnotesize
\setlength{\tabcolsep}{9.03pt}%
\begin{tabular}{l c c ccc ccc ccc c}
\toprule
& & & \multicolumn{3}{c}{Backward Tracing} & \multicolumn{3}{c}{Realtime Perception} & \multicolumn{3}{c}{Forward Response} & \\
\cmidrule(lr){4-6} \cmidrule(lr){7-9} \cmidrule(lr){10-12}
\hdrmid{1}{1}{Method} & \hdrmid{1}{1}{Size} & \hdrmid{1}{1}{Avg} & NA & MCA & OEA & NA & MCA & OEA & NA & MCA & OEA & \hdrmid{1}{1}{ATA} \\
\midrule
Qwen2.5-VL~\cite{qwen25vl}                         & 7B & 27.5 & 13.7 & 41.3 & 19.0 & 21.4 & 36.9 & 54.4 & 14.0 & 30.9 & 16.1 & -- \\
Qwen3-VL~\cite{qwen3vl}                            & 4B & 32.8 & 29.6 & 41.0 & 7.0 & 41.2 & 50.8 & 50.1 & 32.6 & 30.4 & 12.5 & -- \\
Qwen3.5~\cite{qwen35}                              & 4B & 31.6$^\S$ & 24.2 & 46.0 & 5.8 & 40.1 & 45.4 & 53.5 & 25.8 & 31.2 & 12.5 & -- \\
\midrule
Cambrian-S~\cite{cambrians}                        & 7B & 31.6 & 24.5 & 43.0 & 17.8 & 30.0 & 46.1 & 49.3 & 28.8 & 32.8 & 12.1 & -- \\
VST~\cite{vst}                                     & 7B & 29.9 & 26.6 & 36.5 & 5.3 & 42.5 & 53.9 & 47.7 & 26.5 & 23.3 & 6.9 & -- \\
SenseNova-SI-1.5~\cite{sensenovasi}                    & 8B & 30.8 & 26.1 & 40.8 & 4.9 & 47.4 & 61.4 & 30.1 & 30.1 & 34.0 & 2.3 & -- \\
Spatial-MLLM~\cite{spatialmllm}                    & 4B & 20.8 & 23.8 & 37.1 & 0.1 & 30.5 & 33.6 & 7.1 & 28.2 & 26.6 & 0.3 & -- \\
VLM-3R~\cite{vlm3r}                                & 7B & 31.1 & 25.2 & 42.0 & 8.8 & 38.6 & 46.1 & 50.4 & 30.6 & 33.2 & 4.8 & -- \\
G$^2$VLM~\cite{g2vlm}                              & 2B & 2.3$^\S$ & 7.0 & 0.0 & 0.0 & 6.7 & 0.0 & 0.8 & 6.4 & 0.0 & 0.0 & -- \\ %
GeoVR-$\Omega$~\cite{geovr}                        & 4B & 21.4 & 25.8 & 35.2 & 0.0 & 35.2 & 38.3 & 5.3 & 27.1 & 25.8 & 0.3 & -- \\ %
DepthVLM~\cite{depthvlm}                          & 4B & 32.0 & 31.3 & 37.6 & 8.3 & 35.0 & 53.6 & 49.2 & 31.4 & 28.9 & 12.8 & -- \\ %
\midrule
Spatial-TTT~\cite{spatialttt}                 & 2B & 19.6 & 16.2 & 36.0 & 0.1 & 33.1 & 32.2 & 16.2 & 14.5 & 27.5 & 0.1 & -- \\
Stream3D-VLM~\cite{stream3dvlm}                    & 4B & 56.6 & 57.9 & 74.5 & 36.6 & 58.9 & 70.8 & 59.9 & 54.4 & 62.7 & 33.3 & 68.5 \\
Cambrian-P~\cite{cambrianp}                        & 7B & 26.8 & 21.4 & 41.3 & 3.5 & 32.7 & 39.7 & 35.6 & 28.1 & 29.7 & 9.6 & -- \\
\midrule
\oursrow
\textbf{\ours (ours)}                   & 4B & \textbf{67.5} & 57.0 & \textbf{78.8} & \textbf{57.1} & \textbf{66.7} & 71.2 & 64.3 & \textbf{61.8} & \textbf{83.3} & \textbf{67.7} & \textbf{96.1} \\ %
\oursrow
\textbf{\ours (ours)}                   & 9B & 67.2 & \textbf{58.8} & 78.3 & 53.8 & 64.7 & \textbf{76.3} & \textbf{65.1} & 59.8 & 81.8 & 66.3 & \textbf{96.1} \\ %
\bottomrule
\end{tabular}
\end{table*}

\begin{table}[t]
\providecommand{\hdrmid}[3]{\smash{\raisebox{\dimexpr(\arraystretch\normalbaselineskip*#1+(\aboverulesep+\belowrulesep+\cmidrulewidth)*#2)/2\relax}{#3}}}%
\definecolor{markgreen}{RGB}{77,153,0}%
\definecolor{markred}{RGB}{153,0,0}%
\providecommand{\cmark}{{\color{markgreen}\usefont{U}{pzd}{m}{n}\symbol{51}}}%
\providecommand{\xmark}{{\color{markred}\usefont{U}{pzd}{m}{n}\symbol{55}}}
\centering
\caption{MindCube-Tiny, per setting (1,050 questions): Rotation (200), Among (600) and Around (250). Markers as in \cref{tab:spatial}.}
\label{tab:suppl_mindcube}
\small
\setlength{\tabcolsep}{2.35pt}%
\begin{tabular}{l c c ccc}
\toprule
Method & Size & Overall & Rotation & Among & Around \\
\midrule
Qwen2.5-VL~\cite{qwen25vl}          & 7B & 34.5 & 37.0 & 33.0 & 36.0 \\
Qwen3-VL~\cite{qwen3vl}             & 4B & 24.0 & 33.0 & 17.7 & 32.0 \\
Qwen3.5~\cite{qwen35}               & 4B & 49.1 & 46.0 & 44.7 & 62.4 \\
\midrule
Cambrian-S~\cite{cambrians}         & 7B & 37.8 & 33.0 & 38.8 & 39.2 \\
VST~\cite{vst}                      & 7B & 39.0 & 36.5 & 37.8 & 44.0 \\
SenseNova-SI-1.5~\cite{sensenovasi}     & 8B & 92.0 & \textbf{89.5} & 93.3 & 90.8 \\
Spatial-MLLM~\cite{spatialmllm}     & 4B & 33.0 & 40.0 & 29.2 & 36.8 \\
VLM-3R~\cite{vlm3r}                 & 7B & 38.6 & 33.5 & 43.3 & 31.2 \\
G$^2$VLM~\cite{g2vlm}               & 2B & 41.0 & 36.0 & 44.3 & 36.8 \\
GeoVR-$\Omega$~\cite{geovr}         & 4B & 33.0 & 35.0 & 33.8 & 29.6 \\ %
DepthVLM~\cite{depthvlm}           & 4B & 23.0 & 33.0 & 20.3 & 21.6 \\ %
\midrule
Spatial-TTT~\cite{spatialttt}  & 2B & 71.3 & 58.0 & 70.7 & 83.6 \\
Stream3D-VLM~\cite{stream3dvlm}     & 4B & 32.5 & 33.0 & 29.0 & 40.4 \\
Cambrian-P~\cite{cambrianp}         & 7B & 35.1 & 37.0 & 33.2 & 38.4 \\
\midrule
\oursrow
\textbf{\ours (ours)}           & 4B & 88.8 & 67.5 & 95.2 & 90.4 \\ %
\oursrow
\textbf{\ours (ours)}           & 9B & \textbf{92.5} & 82.5 & \textbf{95.8} & \textbf{92.4} \\ %
\bottomrule
\end{tabular}
\end{table}

\section{Full Results on Spatial Understanding}
\label{sec:suppl_spatial}

\Cref{tab:suppl_vsi,tab:suppl_mindcube,tab:suppl_ost,tab:suppl_stream3d} break the four benchmarks of \cref{tab:spatial} down into their official categories.
All results are evaluated by us with each model's official code (\cref{sec:suppl_eval}), and the base model Qwen3.5-4B and \ours use the same frames, prompts, and greedy decoding.

\paragraph{Protocols.}
We use the official protocol of each benchmark.
\begin{itemize}
\item \emph{VSI-Bench}~\cite{vsibench}: all 5,130 questions with the official prompts and scoring code; 32 frames sampled uniformly over the whole video, the setting of~\cite{vsibench} for open-source models.
Rel.\ Dir.\ is the mean of its three difficulty levels.
\item \emph{MindCube-Tiny}~\cite{mindcube}: the 1,050 questions, none of which shares images with our training questions (\cref{sec:suppl_data}), official raw-QA prompts and evaluator, images of at most $480{\times}480$ pixels.
\item \emph{OST-Bench}~\cite{ostbench}: the official multi-round protocol.
Each round appends its new frames and question to the dialogue, the model's earlier answers stay in the history, and the official evaluator scores all 9,528 questions over 1,386 scans.
\begin{figure*}[tp]
\centering
\includegraphics[width=\textwidth]{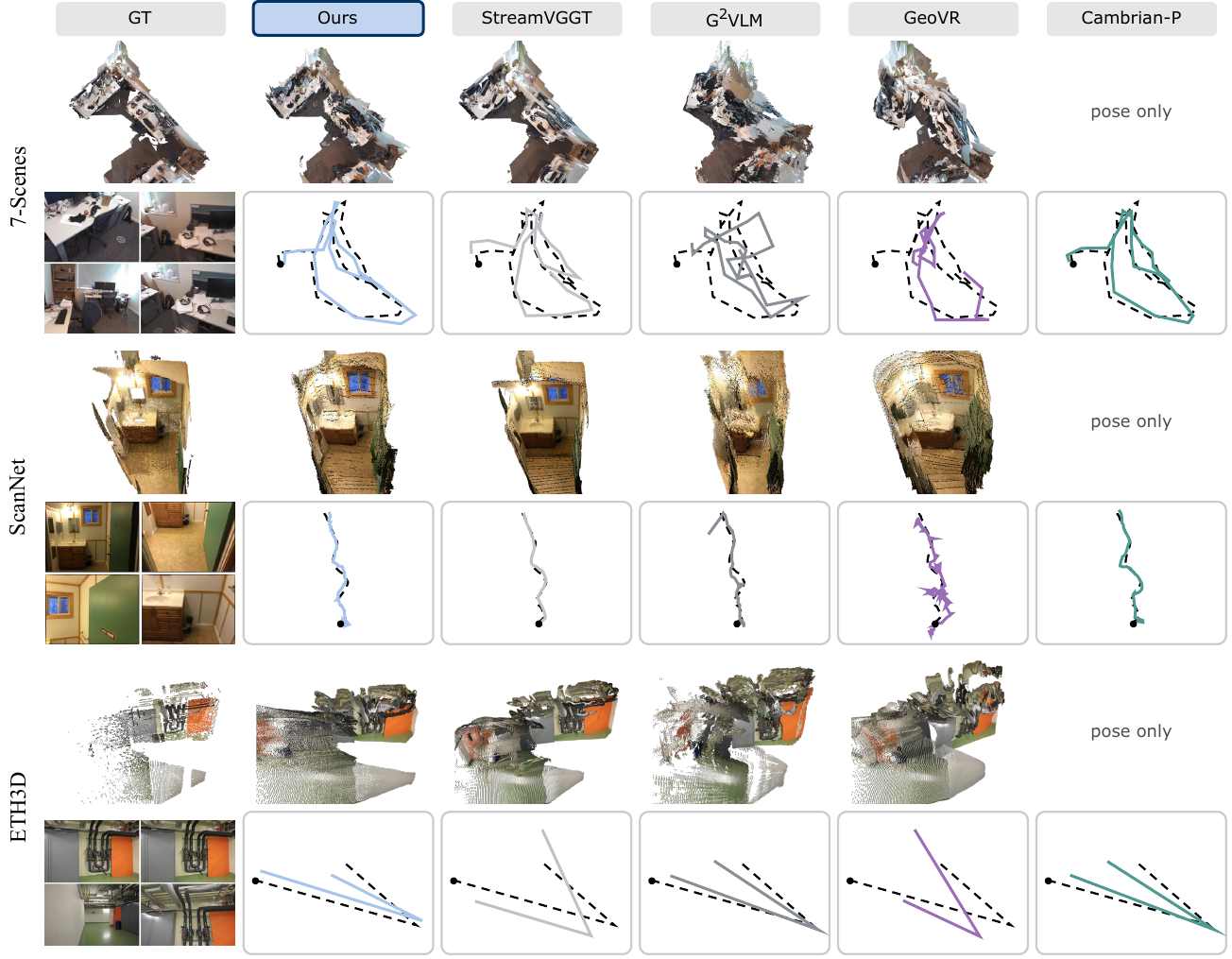}
\captionsetup{skip=4pt}%
\caption{Qualitative reconstruction.
Point maps (upper row of each scene) and top-down camera trajectories (lower row, ground truth dashed) on 7-Scenes office-seq-06, ScanNet scene0727\_00, and ETH3D pipes, with the inputs of \cref{tab:geometry}.
Predictions are aligned to the ground truth by a similarity transform without ICP, and Cambrian-P predicts camera poses only.
On 7-Scenes and ETH3D, the trajectories of StreamVGGT, G$^2$VLM, and GeoVR are recovered from their point maps, as their evaluation code does not store the cameras.}
\label{fig:suppl_recon}
\end{figure*}
\begin{figure*}[tp]
\centering
\includegraphics[width=\textwidth]{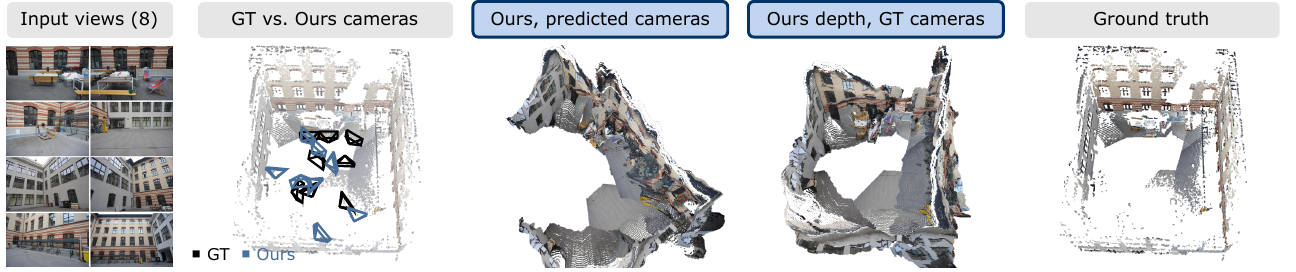}
\captionsetup{skip=4pt}%
\caption{Failure case on ETH3D courtyard.
The eight views face the four sides of a courtyard, with view pairs rotated by up to $178^\circ$.
The cameras predicted by \ours (blue) deviate from the ground truth (black), with a median relative rotation error of $76^\circ$, so its point map folds.
With ground-truth cameras, the same depth maps assemble into the courtyard, showing that the error lies in the relative poses rather than in depth.}
\label{fig:suppl_eth3d_failure}
\end{figure*}
\item \emph{Stream3D-Bench}~\cite{stream3dvlm}: the public release (10,000 questions; the paper version has 10,037).
\ours follows the streaming protocol of~\cite{stream3dvlm}: each question is answered on its own stream with frames at 1\,fps from $t=0$, and the question is attached to the frame at its query time.
No response is possible before that frame; from the query frame on, \ours decides at every frame whether to respond, by taking the most probable of its three state tokens, until it answers.
If it is still silent at the last frame, a response is forced there, which happens for $0.02\%$ of the questions with \ours-4B.
The frame of the response gives the answer time, and ATA is scored with the official rule ($\beta=0.5$).
Questions of one video reuse the computation of their common prefix and then continue as separate streams, so no question or answer is visible to another question.
For models evaluated without streaming input, \cite{stream3dvlm} provides the full video together with the query time; we follow this adaptation for every model without streaming input, feeding all frames at 1\,fps as one video (32 sampled frames for VLM-3R) and stating the query time in the prompt (``This question is asked at $t$ seconds into the video.'').
NA and MCA are scored with the official script.
OEA answers are judged by GPT-4o with the official judging script and its default template.
In 16 CA-1M videos (216 questions), between one and six frames have the other orientation; since a video input requires frames of one size, the offline adaptation letterboxes these frames to the majority size.
\end{itemize}

\section{Qualitative Reconstruction}
\label{sec:suppl_qual}

\cref{fig:suppl_recon} compares the reconstructions on one scene of each geometry benchmark.
On the indoor scenes, \ours produces point maps on par with those of the streaming reconstruction model StreamVGGT, and its trajectories stay close to the ground truth, whereas the trajectories of G$^2$VLM and GeoVR drift on 7-Scenes.

\section{Additional Analysis}
\label{sec:suppl_analysis}

\paragraph{Verbalized geometry.}
The line of \cref{sec:analysis_geo} describes the camera motion over the time span named in the question, with the path length, the net displacement and its clock direction relative to the current heading (``same spot'' below $0.2$\,m), and the signed rotation.
Starting from \ours, we fine-tune LoRA adapters for 1.2K steps with a learning rate of $2{\times}10^{-5}$ on the camera-motion, camera-description, appearance-order, appearance-time, and counting questions of Stream3D-1M~\cite{stream3dvlm}.
Lines are rendered from ground-truth poses during training and from the model's own camera head at test time.
Two components keep the model usable without the line.
\textit{Text dropout} removes the line from $30\%$ of the training samples, and a \textit{geometry anchor} penalizes the relative squared distance ($\lambda{=}100$) between the hidden states of the stream up to the last \texttt{<camera>} query and those of the model before fine-tuning, which keeps the camera head from drifting.
Camera, counting/order, and object questions are scored with the official script, and camera descriptions per field (MRA for the path and the net displacement, exact match for the clock direction, and MRA of the signed angle for the rotation).

\paragraph{ETH3D failure analysis.}
On the $118$ view pairs of the seven outdoor ETH3D scenes rotated by more than $90^\circ$, $43\%$ of our relative rotations err by more than $30^\circ$, compared with $9\%$ for G$^2$VLM, which attends bidirectionally over all views.
Such pairs are hard for any causal model, which cannot use later views to bridge them, and the streaming reconstruction models CUT3R and StreamVGGT are also far behind the offline models on ETH3D, with a completeness of $0.730$ and $0.624$ against $0.21$ to $0.31$ for the offline VGGT, $\pi^3$, and G$^2$VLM (\cref{tab:geometry}).
On the remaining pairs, \ours is more accurate than G$^2$VLM, with a median rotation error of $6.4^\circ$ \vs $8.2^\circ$.
Four scenes account for $75\%$ of the completeness gap between predicted and ground-truth cameras, and \cref{fig:suppl_eth3d_failure} shows one of them.
Intrinsics contribute little, as also replacing the predicted intrinsics adds only $3\%$ of the gain.
\section{Statement on the Use of Third-Party Assets}
\label{sec:suppl_assets}

The authors confirm that all third-party assets listed below, as well as the evaluation benchmarks and compared methods cited in this paper, were used solely for academic research and never for commercial purposes.

\par\smallskip
\begingroup
\footnotesize
\renewcommand{\arraystretch}{0.89}
\noindent\begin{tabular*}{\columnwidth}{@{}l@{\extracolsep{\fill}}r@{}}
\toprule
\textbf{Asset} & \textbf{Source} \\
\midrule[0.4pt]
\rowcolor{black!6}[0pt][0pt]\multicolumn{2}{@{}l@{}}{\strut\textbf{Models}} \\
Qwen3.5-4B & \href{https://huggingface.co/Qwen/Qwen3.5-4B}{Hugging Face} \\
Qwen3.5-9B & \href{https://huggingface.co/Qwen/Qwen3.5-9B}{Hugging Face} \\
Depth Anything~3 & \href{https://github.com/ByteDance-Seed/Depth-Anything-3}{GitHub} \\
\midrule[0.4pt]
\rowcolor{black!6}[0pt][0pt]\multicolumn{2}{@{}l@{}}{\strut\textbf{Code}} \\
Hugging Face Transformers & \href{https://github.com/huggingface/transformers}{GitHub} \\
VGGT & \href{https://github.com/facebookresearch/vggt}{GitHub} \\
G$^2$VLM & \href{https://github.com/InternRobotics/G2VLM}{GitHub} \\
flash-linear-attention & \href{https://github.com/fla-org/flash-linear-attention}{GitHub} \\
PEFT & \href{https://github.com/huggingface/peft}{GitHub} \\
CUT3R & \href{https://github.com/CUT3R/CUT3R}{GitHub} \\
Habitat-Sim & \href{https://github.com/facebookresearch/habitat-sim}{GitHub} \\
\midrule[0.4pt]
\rowcolor{black!6}[0pt][0pt]\multicolumn{2}{@{}l@{}}{\strut\textbf{Geometry datasets}} \\
Co3Dv2 & \href{https://github.com/facebookresearch/co3d}{GitHub} \\
WildRGB-D & \href{https://github.com/wildrgbd/wildrgbd}{GitHub} \\
uCO3D & \href{https://github.com/facebookresearch/uco3d}{GitHub} \\
Kubric MOVi-F & \href{https://github.com/google-research/kubric}{GitHub} \\
ScanNet & \href{http://www.scan-net.org/}{Project page} \\
ScanNet++ & \href{https://kaldir.vc.in.tum.de/scannetpp/}{Project page} \\
ARKitScenes & \href{https://github.com/apple/ARKitScenes}{GitHub} \\
CA-1M & \href{https://github.com/apple/ml-cubifyanything}{GitHub} \\
3RScan & \href{https://github.com/WaldJohannaU/3RScan}{GitHub} \\
Taskonomy & \href{https://github.com/StanfordVL/taskonomy}{GitHub} \\
Hypersim & \href{https://github.com/apple/ml-hypersim}{GitHub} \\
Matterport3D & \href{https://niessner.github.io/Matterport/}{Project page} \\
HM3D & \href{https://aihabitat.org/datasets/hm3d/}{Project page} \\
Aria Synthetic Environments & \href{https://www.projectaria.com/datasets/ase/}{Project page} \\
SceneNet RGB-D & \href{https://robotvault.bitbucket.io/scenenet-rgbd.html}{Project page} \\
FlyingIndoors and Infinigen & \href{https://github.com/princeton-vl/infinigen}{GitHub}\enspace/\enspace \href{https://huggingface.co/datasets/MatchLab/Infinigen}{Hugging Face} \\
MegaDepth & \href{https://www.cs.cornell.edu/projects/megadepth/}{Project page} \\
MegaDepth-X & \href{https://huggingface.co/datasets/y-u-a-n-l-i/MegaDepth-X}{Hugging Face} \\
AerialMegaDepth & \href{https://github.com/kvuong2711/aerial-megadepth}{GitHub} \\
Map-free & \href{https://github.com/nianticlabs/map-free-reloc}{GitHub} \\
DL3DV-10K & \href{https://github.com/DL3DV-10K/Dataset}{GitHub} \\
BlendedMVS & \href{https://github.com/YoYo000/BlendedMVS}{GitHub} \\
MatrixCity & \href{https://city-super.github.io/matrixcity/}{Project page} \\
OmniWorld & \href{https://github.com/yangzhou24/OmniWorld}{GitHub} \\
MVS-Synth & \href{https://phuang17.github.io/DeepMVS/mvs-synth.html}{Project page} \\
Unreal4K & \href{https://github.com/fabiotosi92/SMD-Nets}{GitHub} \\
TartanAir & \href{https://theairlab.org/tartanair-dataset/}{Project page} \\
TartanAir~V2 and TartanGround & \href{https://tartanair.org/}{Project page} \\
Waymo Open Dataset & \href{https://waymo.com/open/}{Project page} \\
nuScenes & \href{https://www.nuscenes.org/}{Project page} \\
Argoverse~2 & \href{https://www.argoverse.org/av2.html}{Project page} \\
KITTI-360 & \href{https://www.cvlibs.net/datasets/kitti-360/}{Project page} \\
Virtual KITTI~2 & \href{https://europe.naverlabs.com/research/computer-vision/proxy-virtual-worlds-vkitti-2/}{Project page} \\
Dynamic Replica & \href{https://github.com/facebookresearch/dynamic_stereo}{GitHub} \\
PointOdyssey & \href{https://pointodyssey.com/}{Project page} \\
Spring & \href{https://spring-benchmark.org/}{Project page} \\
\midrule[0.4pt]
\rowcolor{black!6}[0pt][0pt]\multicolumn{2}{@{}l@{}}{\strut\textbf{Language datasets and benchmarks}} \\
Stream3D-1M and Stream3D-Bench & \href{https://github.com/hanxunyu/Stream3D-VLM}{GitHub} \\
OST-Bench & \href{https://github.com/OpenRobotLab/OST-Bench}{GitHub} \\
VSI-590K & \href{https://huggingface.co/datasets/nyu-visionx/VSI-590K}{Hugging Face} \\
VSI-Bench & \href{https://github.com/vision-x-nyu/thinking-in-space}{GitHub} \\
SPAR-7M & \href{https://huggingface.co/datasets/jasonzhango/SPAR-7M}{Hugging Face} \\
Structured3D & \href{https://github.com/bertjiazheng/Structured3D}{GitHub} \\
MindCube & \href{https://github.com/mll-lab-nu/MindCube}{GitHub} \\
Honey-Data-1M & \href{https://huggingface.co/datasets/Open-Bee/Honey-Data-1M}{Hugging Face} \\
FineVision & \href{https://huggingface.co/datasets/HuggingFaceM4/FineVision}{Hugging Face} \\
OneStreamer-1M & \href{https://huggingface.co/datasets/MCG-NJU/OneStreamer-1M}{Hugging Face} \\
LLaVA-Video-178K & \href{https://huggingface.co/datasets/lmms-lab/LLaVA-Video-178K}{Hugging Face} \\
CinePile & \href{https://huggingface.co/datasets/tomg-group-umd/cinepile}{Hugging Face} \\
\bottomrule
\end{tabular*}\par
\endgroup %

\end{document}